\documentclass[10pt,letterpaper]{article}
\usepackage[T1]{fontenc}
\usepackage{lmodern}
\usepackage[letterpaper,top=24mm,bottom=25mm,left=25mm,right=25mm]{geometry}
\usepackage{microtype}
\usepackage[table,dvipsnames]{xcolor}
\usepackage{graphicx}
\usepackage{amsmath,amssymb,mathtools,bm}
\usepackage{booktabs,array,multirow}
\usepackage{xspace}
\usepackage{enumitem}
\usepackage{float}
\usepackage[section]{placeins}
\usepackage{titlesec}
\usepackage{fancyhdr}
\usepackage{caption,subcaption}
\usepackage[numbers,sort&compress]{natbib}
\usepackage[hyphens]{url}
\usepackage{hyperref}

\definecolor{accent}{HTML}{254B60}
\definecolor{abstractbg}{HTML}{F6F8F9}
\definecolor{abstractborder}{HTML}{D7E1E5}
\definecolor{qlbgreen}{RGB}{0,136,55}
\definecolor{qlbverm}{RGB}{204,51,17}
\definecolor{crestblue}{RGB}{232,241,252}
\definecolor{rowgray}{RGB}{245,246,248}

\hypersetup{
  colorlinks=true,
  allcolors=accent,
  pdftitle={Learning Task Completion: Unified Training for VLA and Egocentric Video},
  pdfauthor={Binjie Zhang, Mike Zheng Shou},
  pdfsubject={Robotic manipulation, vision-language-action models, egocentric video understanding},
  pdfkeywords={Robotic manipulation, vision-language-action models, egocentric video understanding}
}
\newcolumntype{P}[1]{>{\raggedright\arraybackslash}p{#1}}
\newcommand{\method}{CREST\xspace}
\newcommand{\methodlong}{Completion-Guided Representation and Event Supervision for Training\xspace}
\newcommand{\memory}{ESM\xspace}

\newcommand{\upgain}[1]{\textcolor{qlbgreen}{\scriptsize$\uparrow$#1}}
\newcommand{\downgain}[1]{\textcolor{qlbgreen}{\scriptsize$\downarrow$#1}}

\setlist[itemize]{leftmargin=1.4em,itemsep=2.5pt,topsep=3.5pt}
\setlist[enumerate]{leftmargin=1.6em,itemsep=2.5pt,topsep=3.5pt}

\titleformat{\section}{\large\sffamily\bfseries\color{accent}}{\thesection}{0.7em}{}
\titleformat{\subsection}{\normalsize\sffamily\bfseries\color{accent}}{\thesubsection}{0.7em}{}
\titleformat{\subsubsection}{\normalsize\bfseries}{\thesubsubsection}{0.7em}{}
\titleformat{\paragraph}[runin]{\normalsize\bfseries}{}{0pt}{}
\titlespacing*{\section}{0pt}{14pt}{6pt}
\titlespacing*{\subsection}{0pt}{10pt}{4pt}
\titlespacing*{\paragraph}{0pt}{6pt}{0.6em}

\makeatletter
\renewcommand{\maketitle}{%
  \begin{center}
    \noindent\makebox[\linewidth][s]{%
      \includegraphics[height=11mm]{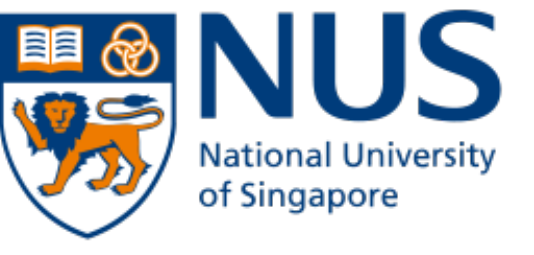}%
      \hfill
      \includegraphics[height=11mm]{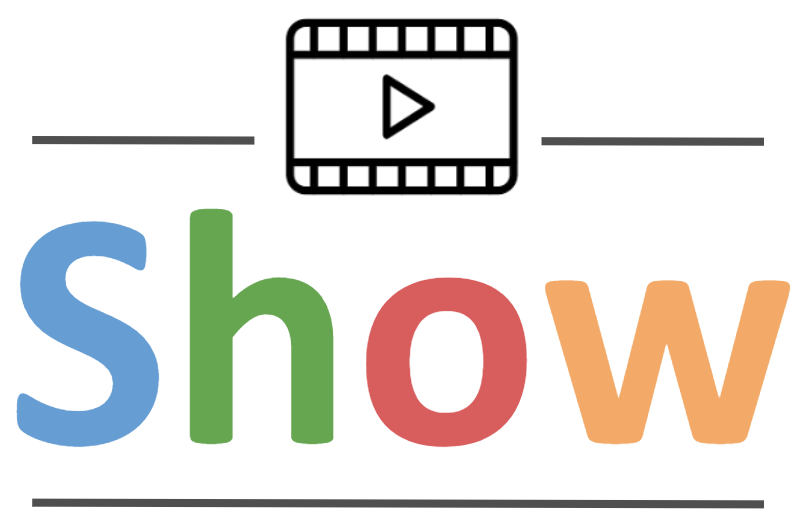}%
    }\par
    \vspace{8pt}
    \rule{\linewidth}{0.5pt}\par
    \vspace{8pt}
    {\fontsize{21}{25}\selectfont\sffamily\bfseries\color{accent}\@title\par}
    \vspace{8pt}
    \rule{\linewidth}{0.5pt}\par
    \vspace{10pt}
    {\normalsize\@author\par}
  \end{center}
  \vspace{8pt}
}
\makeatother

\newsavebox{\abstractbox}
\renewenvironment{abstract}{%
  \begin{lrbox}{\abstractbox}\begin{minipage}{\dimexpr\linewidth-24pt-2\fboxrule\relax}
  \small\setlength{\parskip}{4pt}
  {\sffamily\bfseries\color{accent}Abstract\par}\medskip
}{%
  \end{minipage}\end{lrbox}
  \begingroup\setlength{\fboxsep}{12pt}
  \noindent\fcolorbox{abstractborder}{abstractbg}{\usebox{\abstractbox}}
  \endgroup\par\vspace{8pt}
}

\title{Learning Task Completion: Unified Training for VLA and Egocentric Video}

\author{%
  Binjie Zhang,\quad Mike Zheng Shou\textsuperscript{*}\\[2pt]
  {\small Show Lab, National University of Singapore\\[-1pt]
   \textsuperscript{*}Corresponding author}
}
\date{}

\begin{document}
\maketitle
\begin{abstract}
Vision-language-action (VLA) policies and streaming egocentric video models must track task progress when recurring visual scenes correspond to different stages of completion.
Under this visual-progress aliasing, robotic policies often grasp again after finishing every subgoal (over-acting) or halt one step short (premature stopping), while online video models miss sequential order errors.
To address both failure modes, we propose \textbf{\method} (\emph{\methodlong}), a unified training framework built on two core designs.
First, Completion-Aligned Action Supervision (Action Alignment) turns verified training completions into explicit stopping targets and shorter goal-conditioned prefixes.
Second, Event-Progress Memory Supervision (Event Supervision) trains causal memory on cumulative completed event counts via a lightweight training-only Event Probe alongside failed-attempt counterexamples and our Event-Segmented Memory (\memory).
Removing the Event Probe after training adds zero inference parameters and zero floating-point operations (FLOPs) to the deployed backbone and task head.
Across four robotic memory backbones, three rounds of pretrained VLA adaptation, and two egocentric mistake-detection benchmarks spanning CaptainCook4D and HoloAssist, \method improves manipulation success, long-horizon video ranking, probability calibration, and non-counting spatial tasks.
\par\medskip
{\footnotesize
\setlength{\parskip}{2pt}
\par
\noindent\textbf{Correspondence:} Mike Zheng Shou at \href{mailto:mike.zheng.shou@gmail.com}{\texttt{mike.zheng.shou@gmail.com}}\par
\noindent\textbf{Project Page:} \url{https://showlab.github.io/CREST/}\par
\noindent\textbf{Code:} \url{https://github.com/showlab/CREST} \textit{(coming soon; experimental results and evaluation traces available on the project page)}\par
}

\end{abstract}

\section{Introduction}
\label{sec:intro}

\begin{figure}[t]
  \centering
  \includegraphics[width=\textwidth]{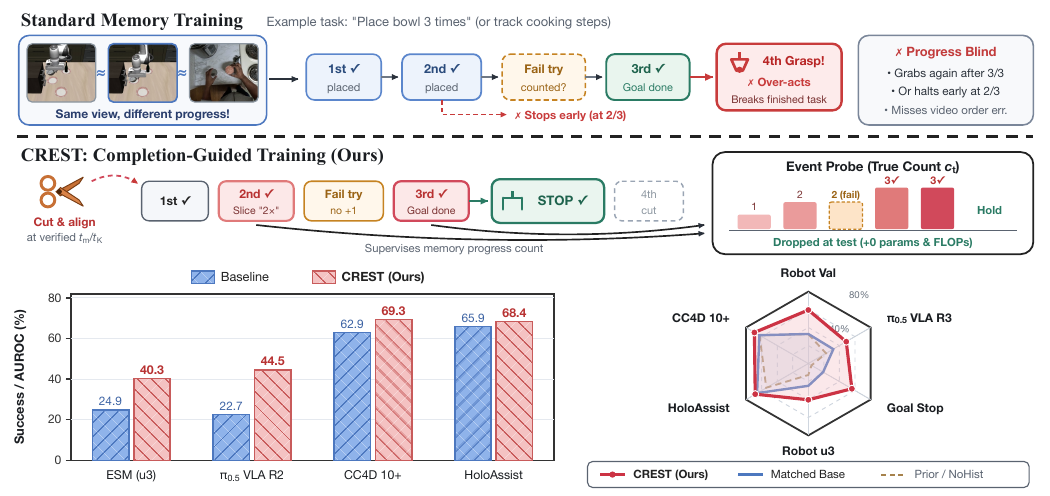}
  \caption{\textbf{\method resolves visual-progress aliasing across embodied control and egocentric video with zero test-time overhead.}
  Top: under nearly identical workspace views, standard memory training confuses failed tries with completed milestones, causing post-completion over-acting, premature stopping, or missed video order errors.
  Middle: \method truncates and aligns post-completion actions to \texttt{STOP} at verified milestones ($t_m / t_K$), slices shorter goal prefixes, and supervises causal memory on true counts $c_t$ via a linear Event Probe dropped at deployment ($+0$ parameters and FLOPs).
  Bottom: across paired bars (left) and the six-axis profile (right), \method consistently outperforms matched baselines on robotic control, $\pi_{0.5}$ VLA adaptation, late-horizon CaptainCook4D, and HoloAssist.}
  \label{fig:teaser}
  \label{fig:overview}
\end{figure}

In embodied artificial intelligence, vision-language-action (VLA) models and streaming egocentric video networks have become primary engines for physical interaction and procedural reasoning~\cite{openvla,pi0,pi05,cc4d,holoassist}.
By pairing pretrained visual backbones with temporal memory modules, recent systems map long observation streams directly to robot actions or online mistake predictions~\cite{memoryvla,prem,prego,provia}.
However, applying generic visual encoders and temporal memories to multi-step procedures overlooks a fundamental property of physical work: how recurring visual scenes interact with cumulative task completion.

Specifically, when workspace views look nearly identical across different stages of progress (\emph{visual-progress aliasing}, Fig.~\ref{fig:teaser}, top), existing training paradigms face two coupled obstacles:
(1) \emph{Post-completion over-acting and progress-blind stopping:} after finishing every requested subgoal, a visuomotor policy frequently fails to recognize completion and grasps again, destroying the finished arrangement (\emph{over-acting}).
Yet strengthening stopping targets without improving progress memory causes the opposite error: the policy halts one subgoal short (\emph{premature stopping} at $K-1$) whenever it confuses failed attempts or elapsed time with genuine completions.
(2) \emph{Long-horizon memory drift and missed sequential errors:} in both multi-repetition manipulation and streaming egocentric procedures, generic temporal memories lack explicit supervision separating completed milestones from unsuccessful tries.
As task horizons lengthen, historical state drifts, leaving policies stalled and video models blind to sequential order errors that depend on completed prerequisites.

Driven by this insight, we propose \textbf{\method} (\emph{\methodlong}, Fig.~\ref{fig:teaser}, middle), a unified training framework that uses verified completions to supervise stopping actions and causal memory.
First, we introduce \textbf{Completion-Aligned Action Supervision} (\textbf{Action Alignment}): using verified completion events from training rollouts, \textbf{Termination Alignment} truncates post-completion re-grasping and replaces the completion-to-closure window with an explicit \texttt{STOP} command, while \textbf{Horizon Slicing} pairs intermediate completed prefixes with shorter sibling instructions to teach goal-conditioned stopping.
Second, we design \textbf{Event-Progress Memory Supervision} (\textbf{Event Supervision}): during training, a lightweight linear \textbf{Event Probe} supervises causal memory on cumulative completed event counts, paired with our multi-hypothesis \textbf{Event-Segmented Memory (\memory)} that archives closed segments via predictive scoring.

Because Event Supervision is architecture-agnostic, it applies directly to Prediction-Regulated Memory (PREM)-style, gated recurrent unit (GRU), causal attention, and streaming video memories.
On robotic control, Event Supervision further incorporates a task-balanced counterexample microbatch of failed attempts to train memory to distinguish failed attempts from completed subgoals, while applying the same count objective directly to streaming video.
Removing the Event Probe after training adds zero inference parameters or floating-point operations (FLOPs) to the deployed backbone and task head.

We evaluate \method across robotic manipulation on LIBERO-Mem~\cite{liberomem}, three rounds of pretrained $\pi_{0.5}$ VLA adaptation~\cite{pi05}, and streaming egocentric procedural benchmarks on CaptainCook4D~\cite{cc4d} and HoloAssist~\cite{holoassist} atop frozen DINOv2~\cite{dinov2} and V-JEPA~2~\cite{vjepa2} encoders.
\method lifts strict success by +15.4 to +22.6 percentage points (pp) across four robotic backbones on sealed evaluation and outperforms strong reinforcement learning (RL) and reward-weighted regression (RWR) baselines by +24.0 to +26.0 pp.
Across three $\pi_{0.5}$ VLA rounds, success rises from 17.5\% at R0 to 48.7\% at R3; within Round~3, Termination Alignment cuts overshoots by 64\% relative to demonstration continuation.
It also improves non-counting spatial tasks (+13.9 to +29.4 pp) and egocentric mistake detection across both benchmarks, gaining +12.7 pp Area Under the ROC Curve (AUROC) at later procedure steps (Steps~15+) and ranking first of eight causal arms in AUROC and error-recognition F1 on HoloAssist.

Our main contributions are:
\begin{itemize}
  \item \textbf{Unified Completion-Guided Training Framework:} We identify over-acting versus premature stopping and long-horizon memory drift under visual-progress aliasing, and propose \method to unite Action Alignment and zero-overhead Event Supervision across VLA control and egocentric video.
  \item \textbf{Event-Segmented Memory and Counterexample Supervision:} We design \memory to separate archived event segments from active dynamics, and integrate failed-attempt counterexamples into Event Supervision without inference overhead.
  \item \textbf{Broad Dual-Domain Validation:} We show consistent gains over 2024--2026 baselines across four robotic memory backbones, pretrained $\pi_{0.5}$ VLA adaptation, and two egocentric benchmarks across two visual encoders.
  \item \textbf{Mechanism Analysis:} Controlled comparisons link these gains to completion-sensitive stopping, linearly decodable progress counts, higher latent segment utilization, and later-step video robustness.
\end{itemize}

\section{Related Work}
\label{sec:related}

\begin{table}[t]
  \centering
  \caption{\textbf{\method unifies completion-guided training across control and egocentric video with zero deployment overhead.}
  Comparison against recent video world models, event-memory world-action models (WAMs), and memory-augmented VLAs (2024--2026) across memory form, progress supervision, domain scope, and inference cost.
  Unlike prior families that add rollout planners, retrieval banks, or trace decoders at test time, \method works across memory backbones and removes its training probe before deployment ($+0$ parameters and FLOPs).}
  \label{tab:wm_compare}
  \resizebox{\textwidth}{!}{%
  \footnotesize
  \setlength{\tabcolsep}{4.5pt}
  \begin{tabular}{@{}P{2.5cm}P{3.9cm}P{3.0cm}P{3.0cm}P{2.2cm}P{2.2cm}@{}}
    \toprule
    Method Family & Representative Works & Memory / State Form & Progress Signal & Domain Scope & Inference Mechanism \\
    \midrule
    Video / Ego World Models & V-JEPA~2~\cite{vjepa2}, LWM~\cite{liu2024world}, LEGO~\cite{lai2025lego}, EgoAgent~\cite{chen2025egoagent}, Cosmos Policy~\cite{cosmospolicy} & Latent dynamics or video rollouts & Implicit visual prediction & Video or robot & World rollout / video encoder \\
    \addlinespace[2pt]
    Event-Memory WAMs & FWM~\cite{fwm}, DIM-WAM~\cite{dimwam}, MaP-WAM~\cite{mapwam}, MemoryWAM~\cite{memorywam}, CogWAM~\cite{cogwam}, WALL-WM~\cite{wallwm} & Event banks or persistent WAM state & Auxiliary progress or event joints & Robot control & Extra WAM / planner head \\
    \addlinespace[2pt]
    Memory VLAs & MemoryVLA~\cite{memoryvla}, STVLA~\cite{stvla}, PREM~\cite{prem}, CGEM~\cite{cgem}, RMR-VLA~\cite{rmrvla} & Retrieval bank, gated RNN, or explicit trace & Prediction error, critic, or trace tokens & Robot control & Retrieval / trace decoding \\
    \addlinespace[2pt]
    \rowcolor{crestblue}
    \textbf{\method (Ours)} & \textbf{Action Alignment + Event Supervision + \memory} & \textbf{Backbone-agnostic (\memory / PREM / GRU / Attn)} & \textbf{Verified completions (action + training probe)} & \textbf{Robot, $\pi_{0.5}$ VLA, \& Ego Video} & \textbf{Backbone + task head; probe removed} \\
    \bottomrule
  \end{tabular}}
\end{table}

\paragraph{Vision-language-action models and temporal memory.}
Pretrained VLAs such as OpenVLA, $\pi_0$, $\pi_{0.5}$, and OpenVLA-OFT achieve strong single-step generalization across diverse manipulation tasks~\cite{openvla,pi0,pi05,oft}.
However, multi-step tasks with recurring visuals require temporal memory to resolve progress ambiguity~\cite{liberomem}.
MemoryVLA retrieves perceptual and cognitive context~\cite{memoryvla}, STVLA combines spatial-aware and temporal memory~\cite{stvla}, and PREM regulates visual updates via prediction errors~\cite{prem}.
Critic-Gated Event Memory (CGEM) stores events driven by changes in predicted success odds~\cite{cgem}, while Recurrent Memory Reasoning VLA (RMR-VLA) emits explicit state traces during execution~\cite{rmrvla}.
In contrast, \method pairs completion-aligned action targets with a training-only Event Probe that shapes latent memory without emitting extra tokens at deployment.

\paragraph{Video world models and world-action models.}
Self-supervised world models learn physical dynamics directly from visual streams.
V-JEPA~2 trains latent predictive video representations for understanding and planning~\cite{vjepa2}, while Large World Model (LWM) scales video-language modeling to million-token contexts~\cite{liu2024world}.
In first-person domains, LEGO generates post-action egocentric frames~\cite{lai2025lego}, EgoAgent jointly models egocentric visual states and actions~\cite{chen2025egoagent,zhang2025egopm}, and Cosmos Policy fine-tunes video world models for visuomotor control~\cite{cosmospolicy}.
A parallel line of world-action models (WAMs) couples action generation with historical event memory.
Feedback World Model (FWM) corrects rollouts from observed execution errors~\cite{fwm}, DIM-WAM supervises diverse historical event banks~\cite{dimwam}, and MaP-WAM gates segment transitions via predicted progress~\cite{mapwam}.
MemoryWAM maintains persistent memory for efficient inference~\cite{memorywam}, CogWAM aligns semantic cognition through event-driven interfaces~\cite{cogwam}, and WALL-WM carves world-action modeling at event joints~\cite{wallwm}.
As summarized in Table~\ref{tab:wm_compare}, \method complements these models as a lightweight training paradigm that aligns stopping actions and latent progress across both control and video at zero test-time cost.

\paragraph{Rollout post-training and event-segmented memory.}
Interactive imitation queries experts on learner-visited states~\cite{dagger,gn0}, while Reinforced Self-Training (ReST), Reward rAnked FineTuning (RAFT), RWR, and REINFORCE Leave-One-Out (RLOO) filter, rank, or weight policy rollouts~\cite{rest,raft,rwr,rloo,regrpo2026}.
Hindsight Experience Replay (HER) relabels achieved outcomes for off-policy RL~\cite{her}.
\method instead uses verified completion boundaries both to replace post-completion actions with \texttt{STOP} and to slice prefixes into shorter instructed demonstrations.
On the architectural side, Bayesian online changepoint detection tracks segment run-length uncertainty~\cite{bocpd}, and particle-filter recurrent neural networks (RNNs) propagate weighted latent hypotheses~\cite{pfrnn}.
Building on these ideas, \memory maintains competing stay-or-switch segmentations with closed-segment archives and independent predictive scoring, remaining complementary to architecture-agnostic Event Supervision.

\paragraph{Egocentric procedural understanding.}
First-person benchmarks evaluate long-horizon mistake detection and step tracking across cooking and assembly, including CaptainCook4D~\cite{cc4d}, HoloAssist~\cite{holoassist}, and IndustReal~\cite{industreal,zhang2020vtg}.
Recent online detectors compare recognized versus expected actions (PREGO)~\cite{prego}, learn differentiable task graphs~\cite{taskgraph}, fuse RGB with hand pose via Q-Formers (MistSense)~\cite{mistsense}, or track explicit procedure automata (PROVIA)~\cite{provia}.
For procedure step recognition (PSR), STORM-PSR combines spatio-temporal transformers with object detectors~\cite{stormpsr}.
Built atop frozen DINOv2~\cite{dinov2} and V-JEPA~2~\cite{vjepa2} encoders~\cite{taca2023,zhang2022hotrefresh,zhang2022ijcai,darwinianmodelupgrades2023}, \method takes an orthogonal route: supervising causal memory with training-only completion counts improves mistake ranking, late-horizon recall, and calibration with zero test-time latency.

\section{Methodology}
\label{sec:method}

\begin{figure}[t]
  \centering
  \includegraphics[width=\textwidth]{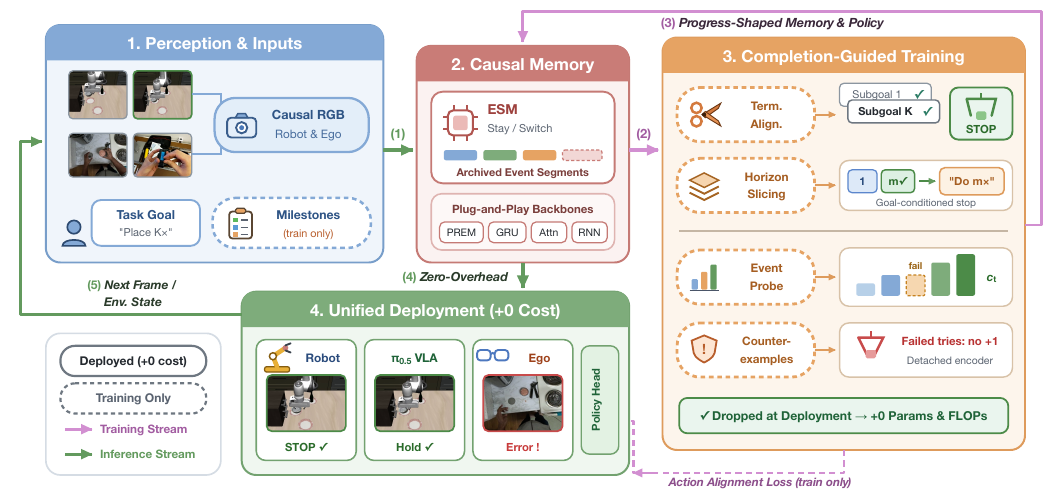}
  \caption{\textbf{The unified \method training and zero-overhead deployment pipeline.}
  Solid boxes and green arrows show the inference stream, whereas dashed boxes and purple arrows mark training-only components.
  (1)--(3) Causal RGB frames and task goals enter \memory or any plug-and-play backbone (PREM-style, GRU, attention, or RNN), where Termination Alignment and Horizon Slicing supervise stopping actions and an Event Probe with detached-encoder counterexamples supervises cumulative counts $c_t$.
  (4)--(5) Removing all dashed training modules at deployment yields identical closed-loop robot, $\pi_{0.5}$ VLA, and egocentric video networks with $+0$ parameters and FLOPs.}
  \label{fig:method_flow}
  \label{fig:method}
\end{figure}

\method turns verified completion events into two coupled training signals: \textbf{Action Alignment} (Design~1) and \textbf{Event Supervision} (Design~2), paired with our Event-Segmented Memory (\memory).
Figure~\ref{fig:method_flow} illustrates the full four-stage pipeline, showing how every training-only module drops cleanly at deployment with zero inference cost.

\subsection{Motivating Observations and Problem Formulation}
\label{sec:diagnosis}

To diagnose why memory policies fail under visual-progress aliasing, we examine baseline rollouts on LIBERO-Mem~\cite{liberomem} and procedural errors on CaptainCook4D~\cite{cc4d}.
On LIBERO-Mem, over-acting causes 47.9\% of all baseline failures on \memory and 49.5\% on PREM-style memory.
On repeated tasks requiring three to seven placements, over-acting climbs to 65.8\% on \memory and 72.6\% on PREM-style.
The policy completes every requested subgoal yet grasps again and destroys the finished arrangement.

Simply strengthening stopping targets without Event Supervision creates the opposite error.
Under hold extension or horizon slicing alone, late re-grasps fall sharply (from 31 to 13 under hold extension), while premature stops surge from 5 to 19 episodes, with 14 of those 19 halting one subgoal short at $K-1$.
A parallel bottleneck emerges in egocentric cooking videos: sequential order errors alone form 60.7\% (367 of 605) of all CaptainCook4D test mistakes, where flagging an error requires tracking which prior steps actually finished.

These diagnostics expose two coupled bottlenecks: actions require explicit completion-aligned stopping targets, and causal memories require explicit progress supervision separating completed milestones from failed attempts.
Formally, at time $t$, a causal encoder maps visual history $o_{0:t}$ into memory state $h_t$.
A task head reads $h_t$ to predict either a robot action $\hat{a}_t$ (given proprioception and goal instruction $q(K)$) or a video mistake score $\hat{y}_t$.
During training, verified completion events logged at step indices $s_1 < \cdots < s_K$ define the cumulative progress count $c_t = \sum_j \mathbf{1}[s_j < t]$, which increments at the first observation after each completion ($s_j + 1$); neither event labels nor the Event Probe enter inference.

\subsection{Completion-Aligned Action Supervision}
\label{sec:design1}

\paragraph{Termination Alignment.}
We collect policy rollouts from training initial states and keep successful episodes unchanged.
For failed episodes that satisfy all $K$ subgoals before grasping again, we set $t_K = s_K$ at the final logged completion step and locate the first subsequent gripper-closure onset:
\begin{equation}
  t_{\mathrm{close}} = \min\{t > t_m : g_{t-1} \le 0,\; g_t > 0\},
  \label{eq:close}
\end{equation}
where $g_t$ denotes the recorded gripper command and $m = K$.
We retain recorded frames on $[0, t_{\mathrm{close}})$ and replace actions on $[t_K, t_{\mathrm{close}})$ with an absorbing \texttt{STOP} command $a_{\mathrm{STOP}} = (0, 0, 0, 0, 0, 0, -1)$.
This zero-displacement (six degrees of freedom, DoF) open-gripper target teaches clean termination directly on policy-visited states without simulator replay.

\paragraph{Horizon Slicing.}
When each scene pairs with only one repetition count, a policy can memorize scene timing instead of reading the goal instruction.
For sibling tasks sharing the same scene, object, and repeated skill with a smaller target $m < K$, we slice the trajectory at intermediate completion $t_m$.
On LIBERO-Mem, this spans bowl counts $\{1, 3, 5, 7\}$ and bottle counts $\{1, 3\}$.
We retain observations up to $t_{\mathrm{close}}$ from Eq.~\eqref{eq:close} and relabel the prefix with sibling instruction $q(m)$.
Both operators follow one unified target rule for any target $m \le K$:
\begin{equation}
  \widetilde{a}_t^{(m)} =
  \begin{cases}
    a_t, & 0 \le t < t_m,\\
    a_{\mathrm{STOP}}, & t_m \le t < t_{\mathrm{close}},
  \end{cases}
  \label{eq:repair}
\end{equation}
where Termination Alignment sets $m = K$ and Horizon Slicing uses sibling counts $m < K$ across demonstrations and rollouts.
Together, they teach the policy both when to stop and how to bind termination to the requested goal count.

\subsection{Event-Progress Memory Supervision and \memory}
\label{sec:design2}

\paragraph{Event Probe and unified objective.}
Action Alignment alone cannot resolve visual-progress aliasing if memory confuses failed grasps with completed subgoals.
During training, we attach a lightweight linear \textbf{Event Probe} to memory state $h_t$ and optimize a unified multi-task objective:
\begin{equation}
  \mathcal{L}_{\mathrm{total}} = \mathcal{L}_{\mathrm{task}}\!\left(f_\theta(o_{0:t}, h_t), y_t\right) + \lambda\,\mathcal{L}_{\mathrm{event}}\!\left(\operatorname{Readout}(h_t), c_t\right),
  \label{eq:probe}
\end{equation}
where $\mathcal{L}_{\mathrm{task}}$ is the action or error-detection loss, $\mathcal{L}_{\mathrm{event}}$ is cross-entropy over cumulative count $c_t$, and $\lambda$ balances both terms.

In the four-backbone robotic setting, $\operatorname{Readout}(h_t)$ computes per-hypothesis distributions $p_t^b = \operatorname{softmax}(W h_t^b + b_0)$ and optimizes mixture negative log-likelihood (NLL) $-\log(\sum_b w_t^b p_t^b[c_t])$.
Single-state memories use linear cross-entropy.
In the counterexample-balanced setting, the Event Probe instead operates on the pooled readout $\bar{h}_t = \sum_b w_t^b h_t^b$ with linear cross-entropy across both standard and counterexample batches.
\method adds no inference parameters or FLOPs to the same backbone and task head; removing the Event Probe from a trained checkpoint leaves its task outputs numerically identical.

\paragraph{Event-Segmented Memory (\memory).}
To structure recurring visual histories without state interference, \memory maintains $B = 4$ competing segmentation hypotheses at each history step.
Each hypothesis $b$ stores an active segment state $u_t^b$, a recurrent closed-segment archive state $r_t^b$, a capped segment counter $n_t^b \in \{0, \ldots, 16\}$, a duration $\tau_t^b$, and a normalized weight $w_t^b$.
At each step, every hypothesis proposes two transitions.
\emph{Stay} updates the active segment and increments $\tau_t^b$, whereas \emph{Switch} writes the active summary into $r_{t^-}^{b,\mathrm{sw}} = \operatorname{GRU}_{\mathrm{arch}}(u_{t-1}^b, r_{t-1}^b)$, increments $n_t^b$, and opens a fresh segment.

Before incorporating the incoming visual feature $e_t$, each of the $2B$ candidates predicts $\hat{e}_t^{b,z}$ ($z \in \{\mathrm{stay}, \mathrm{sw}\}$) solely from its own segment history and archive.
Candidate unnormalized log-weights combine a learned stay-or-switch hazard prior with visual prediction accuracy:
\begin{equation}
  \log \tilde{w}_t^{b,z} = \log w_{t-1}^b + \log p_{\mathrm{haz}}(z \mid u_{t-1}^b, \tau_{t-1}^b) - \gamma \|\hat{e}_t^{b,z} - e_t\|_2^2.
  \label{eq:esm}
\end{equation}
We keep the top $B$ candidates, renormalize $w_t^b$, and update their active states with $e_t$.
Each readout $h_t^b$ concatenates the active state, closed-segment archive, and a shared 8-step motion window; at deployment, the robot action head selects the highest-weight (maximum a posteriori, MAP) hypothesis.
Event Supervision is architecture-agnostic and applies directly to PREM-style memory, GRU, causal attention, and streaming video RNNs without requiring \memory.

\paragraph{Failed-attempt counterexamples and decoupled updates.}
Aligned prefixes stop before late re-grasps, timeouts, and stalled grasps, leaving failed histories under-represented in memory training.
To supervise memory across failed histories as well, \method pools multi-hypothesis readouts into $\bar{h}_t = \sum_b w_t^b h_t^b$ and pairs each standard 16-episode robot batch with a task-balanced microbatch of four failed rollouts.
On counterexamples, visual encoder gradients are detached and task losses are zeroed, so failed histories supervise only the memory and Event Probe.
Task and auxiliary gradients are clipped independently to norm 1.0 before stepping, teaching memory that unsuccessful attempts do not increment progress without diluting demonstrations or fitting bad actions.

\subsection{Unified Training Across Domains}
\label{sec:instantiation}

\method applies one unified completion-guided principle across embodied control and streaming egocentric video (complete training pseudocode, domain configurations, and hyperparameters appear in Appendix~\ref{app:algo}).
For from-scratch robot policies on LIBERO-Mem, memory and action heads train jointly atop frozen DINOv2-reg ViT-B/14 features using Action Alignment and Event Supervision.
For pretrained $\pi_{0.5}$ VLA adaptation, Termination Alignment fine-tunes the VLA and a linear plus LayerNorm (LN) memory projector atop a frozen \memory MAP token.

For egocentric procedural understanding, we train a causal memory atop causal visual features (DINOv2-reg on CaptainCook4D, V-JEPA~2 on HoloAssist) with Event Supervision predicting cumulative completed steps alongside binary step-error detection using recording-disjoint 5-fold out-of-fold (OOF) thresholds.
Across every domain, verified completion events guide training while leaving the deployed inference network untouched.

\section{Experiments}
\label{sec:experiments}

\subsection{Experimental Setup}
\label{sec:setup}

We evaluate \method across closed-loop robotic manipulation, pretrained VLA adaptation, and streaming egocentric procedural understanding.
Robotic experiments use LIBERO-Mem~\cite{liberomem}, built atop LIBERO~\cite{libero}, covering ten manipulation tasks across four families.
These span single-cycle tasks (T1 bowl 1$\times$, T2 bottle 1$\times$), repeated tasks (T3 bowl 3$\times$, T4 bottle 3$\times$, T5 bowl 5$\times$, T6 bowl 7$\times$), bowl swaps (T7--T8), and two-stage spatial tasks (T9--T10).
We report \emph{strict success} (task completion preserved until episode end) alongside post-completion over-acting counts.
All quantitative results are averaged over multiple independent training runs evaluated on identical initial states or recordings (paired bootstrap summaries appear in Appendix~\ref{app:ablations}).

For robotic control from scratch, we test four causal memory backbones: \memory, PREM-style memory~\cite{prem}, GRU~\cite{cho2014learning}, and causal attention~\cite{vaswani2017attention}.
Evaluation spans validation (100 episodes), official unseen layouts (200 episodes), and sealed \emph{unseen3} (300 episodes).
We also compare against matched-budget strong baselines: step-reward RL inspired by RLOO~\cite{rloo}, masked RWR~\cite{rwr}, and explicit-state conditioning modeled after RMR-VLA~\cite{rmrvla}.
For VLA adaptation, we fine-tune pretrained $\pi_{0.5}$~\cite{pi05} with frozen \memory memory and compare Termination Alignment against demonstration continuation across three rounds (R1--R3).

For egocentric procedural understanding, we evaluate \method on CaptainCook4D~\cite{cc4d} and HoloAssist~\cite{holoassist}.
CaptainCook4D uses the official Recording Split $\mathcal{R}$ test set (109 recordings, 1,542 steps, 605 mistakes) with frozen DINOv2-reg~\cite{dinov2}.
We also run cross-encoder validation on DINOv2-reg and V-JEPA~2~\cite{vjepa2} (62 recordings, 884 steps) plus next-step anticipation.
HoloAssist uses the official 207-recording validation set (17,904 steps, 939 mistakes) with frozen V-JEPA~2.
We report step-level Average Precision (AP), AUROC, streaming recall across false-alarm budgets (R@0.1--1.0FA), error-recognition F1, Brier score, and Expected Calibration Error (ECE) against matched controls and 2024--2026 baselines~\cite{cc4d,prego,mistsense,provia}.

\subsection{Robotic Manipulation and \texorpdfstring{$\pi_{0.5}$}{pi0.5} VLA Adaptation}
\label{sec:robot_results}

\begin{table}[t]
  \centering
  \caption{\textbf{\method consistently lifts robotic manipulation across four memory backbones, matched-budget baselines, and three $\pi_{0.5}$ VLA adaptation rounds on LIBERO-Mem.}
  Strict success (\%) is reported across validation, official unseen, and sealed unseen3 splits, with green arrows marking gains over each matched baseline.
  (a) \method improves all four from-scratch architectures by $+15.4$ to $+22.6$ pp on sealed unseen3, with \memory reaching the highest accuracy (40.3\%).
  (b)--(c) Under identical feedback budgets, \method surpasses Step-Reward RL, Masked RWR, and explicit-state conditioning, while Termination Alignment raises pretrained $\pi_{0.5}$ VLA success $2.78\times$ from its 17.5\% R0 origin to 48.7\% in Round~3 and cuts overshoots by 64\%.}
  \label{tab:robot_main}
  \resizebox{\textwidth}{!}{%
  \begin{tabular}{@{}llcccc@{}}
    \toprule
    \multicolumn{6}{l}{\textbf{(a) Multi-architecture generalization from scratch (Demos Only vs. \method)}} \\
    \midrule
    Memory Backbone & Method & Val (100/run) & Unseen (200/run) & Sealed Unseen3 (300/run, 3 runs) & Unseen3 Gain \\
    \midrule
     & Demos Only & 33.0 & 28.0 & 24.9 & \\
    \multirow{-2}{*}{\memory (Ours)} & \textbf{\method} & \textbf{59.7} & \textbf{49.7} & \textbf{40.3} & \multirow{-2}{*}{\upgain{+15.4 pp}} \\
    \rowcolor{rowgray}
     & Demos Only & 25.7 & 23.2 & 19.6 & \\
    \rowcolor{rowgray}
    \multirow{-2}{*}{PREM-style~\cite{prem} (2026)} & \textbf{\method} & \textbf{50.7} & \textbf{46.8} & \textbf{37.1} & \multirow{-2}{*}{\upgain{+17.6 pp}} \\
     & Demos Only & 19.3 & 18.0 & 13.6 & \\
    \multirow{-2}{*}{GRU~\cite{cho2014learning}} & \textbf{\method} & \textbf{53.3} & \textbf{41.8} & \textbf{36.1} & \multirow{-2}{*}{\upgain{+22.6 pp}} \\
    \rowcolor{rowgray}
     & Demos Only & 17.0 & 13.7 & 12.8 & \\
    \rowcolor{rowgray}
    \multirow{-2}{*}{Causal Attention~\cite{vaswani2017attention}} & \textbf{\method} & \textbf{42.0} & \textbf{32.7} & \textbf{30.3} & \multirow{-2}{*}{\upgain{+17.6 pp}} \\
    \midrule
    \multicolumn{6}{l}{\textbf{(b) Matched-budget strong feedback and explicit-state baselines on \memory}} \\
    \midrule
    Comparison Setting & Baseline Method & Evaluation Split & Baseline (\%) & \textbf{\method (\%)} & Gain \\
    \midrule
    Online RL (RLOO-style~\cite{rloo}, 2024) & Step-Reward RL (1$\times$ / 4$\times$) & Val / Unseen & 34.7 / 31.5 (1$\times$) & \textbf{58.7 / 49.3} & \upgain{+24.0 / +17.8 pp} \\
    Reward Regression~\cite{rwr} & Masked RWR & Val / Unseen & 32.7 / 29.0 & \textbf{58.7 / 49.3} & \upgain{+26.0 / +20.3 pp} \\
    Explicit-State Cond.~\cite{rmrvla} (2026) & Teacher / Self-State Head & Repeated Val & 54.0 / 53.5 & \textbf{56.0} (+0 test) & \upgain{+2.0 / +2.5 pp} \\
    \midrule
    \multicolumn{6}{l}{\textbf{(c) Pretrained $\pi_{0.5}$ VLA~\cite{pi05} (CoRL 2025) + frozen \memory: Demo Continuation vs. Termination Alignment (R0 origin: 17.5\%)}} \\
    \midrule
    Adaptation Round & Evaluation Split & Demo Cont. (\%) & \textbf{Term. Align. (\%)} & Overshoots & Success Gain \\
    \midrule
    Round 1 (from R0 origin) & Official Unseen (400 eps) & 17.8 & \textbf{27.8} & 205 $\rightarrow$ \textbf{158} \downgain{23\%} & \upgain{+10.0 pp} \\
    \rowcolor{rowgray}
    Round 2 (from R1 parent) & Official Unseen (600 eps) & 22.7 & \textbf{44.5} & 280 $\rightarrow$ \textbf{111} \downgain{60\%} & \upgain{+21.8 pp} \\
    Round 3 (from R2 parent) & Official Unseen (600 eps) & 32.0 & \textbf{48.7} & 216 $\rightarrow$ \textbf{77} \downgain{64\%} & \upgain{+16.7 pp} \\
    \bottomrule
  \end{tabular}}
\end{table}

\begin{figure}[t]
  \centering
  \includegraphics[width=\textwidth]{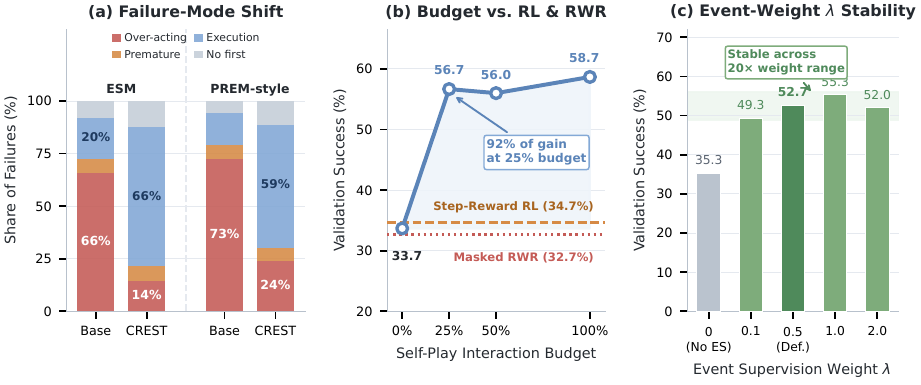}
  \caption{\textbf{\method reduces post-completion over-acting across interaction budgets and event-loss weights on LIBERO-Mem.}
  (a) Failure-mode breakdown on repeated tasks: \method slashes over-acting (red) from 66\% to 14\% on \memory and from 73\% to 24\% on PREM-style without inflating premature stopping (orange).
  (b) Self-play budget curve on \memory: just 25\% of the 1$\times$ interaction budget achieves 56.7\% validation success (92\% of full-budget gain), far above full-budget Step-Reward RL (34.7\%) and Masked RWR (32.7\%).
  (c) Validation success across event-supervision weights $\lambda$: performance stays tightly clustered (49.3\%--55.3\%, vs.\ 35.3\% without Event Supervision) over a $20\times$ range $\lambda \in [0.1, 2.0]$.}
  \label{fig:robot_vla}
\end{figure}

\paragraph{\method consistently improves all four memory backbones across every run and split.}
Table~\ref{tab:robot_main}a reports strict success across all four architectures and evaluation splits, while Table~\ref{tab:robot_perrun} shows per-run consistency.
On sealed unseen3 (900 total episodes per arm), \method lifts \memory from 24.9\% to 40.3\% (+15.4 pp) and PREM-style from 19.6\% to 37.1\% (+17.6 pp).
GRU rises from 13.6\% to 36.1\% (+22.6 pp), and causal attention climbs from 12.8\% to 30.3\% (+17.6 pp).
Every independent training run outperforms its matched baseline by +12.0 to +32.0 pp (Table~\ref{tab:robot_perrun}), while over-acting drops by 67\% to 89\% across all four backbones (Table~\ref{tab:robot_pertask}a; failure shares in Fig.~\ref{fig:robot_vla}a).
Completion-guided training delivers reliable, architecture-agnostic gains, with \memory achieving the strongest overall accuracy.

\begin{table}[t]
  \centering
  \caption{\textbf{Per-task LIBERO-Mem breakdown reveals broad repeated-task gains, sharp over-acting drops, and non-counting spatial spillover.}
  Entries report strict success (\%) as \emph{Baseline / \method} (with summary columns showing \emph{Baseline $\rightarrow$ \method} and post-completion over-acting episode counts) across single-cycle (T1--T2), repeated (T3--T6), swap (T7--T8), and two-stage spatial (T9--T10) tasks.
  (a) On sealed unseen3 (900 episodes per arm), \method boosts repeated tasks by $+14.7$ to $+25.3$ pp, cuts over-acting by 67\%--89\%, and transfers strongly to non-counting spatial tasks (T9--T10, $+13.9$ to $+29.4$ pp on PREM-style, GRU, and attention).
  (b) Across Rounds~1--3 of $\pi_{0.5}$ VLA adaptation on official unseen, Termination Alignment scales single-cycle tasks to 75\%--80\% and 7-repeat T6 to 38.3\%.}
  \label{tab:robot_pertask}
  \resizebox{\textwidth}{!}{%
  \begin{tabular}{@{}lcccccccccccc@{}}
    \toprule
    Model / Round & T1 (1$\times$) & T2 (1$\times$) & T3 (3$\times$) & T4 (3$\times$) & T5 (5$\times$) & T6 (7$\times$) & T7--T8 & T9 (Spat.) & T10 (Spat.) & T3--T6 & T9--T10 & Over-act \\
    \midrule
    \multicolumn{13}{l}{\textbf{(a) From-scratch backbones on sealed unseen3 (Demos Only / \method)}} \\
    \memory & 30.0 / \textbf{70.0} & 31.1 / \textbf{51.1} & 4.4 / \textbf{50.0} & 10.0 / \textbf{34.4} & 14.4 / \textbf{33.3} & 1.1 / \textbf{13.3} & 0.0 / \textbf{0.6} & 72.2 / \textbf{73.3} & \textbf{85.6} / 76.7 & 7.5 $\rightarrow$ \textbf{32.8} & 78.9 $\rightarrow$ 75.0 & 113 $\rightarrow$ \textbf{12} \\
    \rowcolor{rowgray}
    PREM-style & 22.2 / \textbf{61.1} & 44.4 / 44.4 & 2.2 / \textbf{36.7} & 13.3 / \textbf{37.8} & 3.3 / \textbf{24.4} & 1.1 / \textbf{6.7} & 0.0 / \textbf{1.7} & 54.4 / \textbf{76.7} & 54.4 / \textbf{80.0} & 5.0 $\rightarrow$ \textbf{26.4} & 54.4 $\rightarrow$ \textbf{78.3} \upgain{+23.9} & 103 $\rightarrow$ \textbf{24} \\
    GRU & 25.6 / \textbf{68.9} & 28.9 / \textbf{51.1} & 3.3 / \textbf{48.9} & 5.6 / \textbf{36.7} & 5.6 / \textbf{22.2} & 1.1 / \textbf{6.7} & 0.0 / \textbf{1.1} & 41.1 / \textbf{58.9} & 24.4 / \textbf{65.6} & 3.9 $\rightarrow$ \textbf{28.6} & 32.8 $\rightarrow$ \textbf{62.2} \upgain{+29.4} & 117 $\rightarrow$ \textbf{23} \\
    \rowcolor{rowgray}
    Causal Attn & 16.7 / \textbf{71.1} & 16.7 / \textbf{51.1} & 0.0 / \textbf{32.2} & 3.3 / \textbf{23.3} & 6.7 / \textbf{13.3} & 2.2 / 2.2 & 0.6 / 0.6 & 35.6 / \textbf{48.9} & 45.6 / \textbf{60.0} & 3.1 $\rightarrow$ \textbf{17.8} & 40.6 $\rightarrow$ \textbf{54.4} \upgain{+13.9} & 154 $\rightarrow$ \textbf{51} \\
    \midrule
    \multicolumn{13}{l}{\textbf{(b) Pretrained $\pi_{0.5}$ VLA + frozen \memory on official unseen (Demo Cont. / Termination Alignment)}} \\
    Round 1 & 5.0 / \textbf{10.0} & 10.0 / \textbf{25.0} & 5.0 / \textbf{20.0} & 22.5 / \textbf{27.5} & 5.0 / \textbf{40.0} & 2.5 / \textbf{10.0} & 7.5 / \textbf{17.5} & 32.5 / \textbf{37.5} & 80.0 / 72.5 & 8.8 $\rightarrow$ \textbf{24.4} & 56.2 $\rightarrow$ 55.0 & 205 $\rightarrow$ \textbf{158} \\
    \rowcolor{rowgray}
    Round 2 & 3.3 / \textbf{58.3} & 10.0 / \textbf{65.0} & 13.3 / \textbf{46.7} & 43.3 / \textbf{48.3} & 16.7 / \textbf{48.3} & 6.7 / \textbf{38.3} & 15.0 / \textbf{17.5} & 33.3 / \textbf{40.0} & 70.0 / 65.0 & 20.0 $\rightarrow$ \textbf{45.4} & 51.7 $\rightarrow$ \textbf{52.5} & 280 $\rightarrow$ \textbf{111} \\
    Round 3 & 28.3 / \textbf{75.0} & 38.3 / \textbf{80.0} & 23.3 / \textbf{61.7} & 46.7 / \textbf{48.3} & 26.7 / \textbf{56.7} & 21.7 / \textbf{38.3} & 17.5 / 14.2 & 35.0 / \textbf{38.3} & 65.0 / 60.0 & 29.6 $\rightarrow$ \textbf{51.2} & 50.0 $\rightarrow$ 49.2 & 216 $\rightarrow$ \textbf{77} \\
    \bottomrule
  \end{tabular}}
\end{table}

\begin{table}[t]
  \centering
  \small
  \setlength{\tabcolsep}{10pt}
  \caption{\textbf{Every independent training run improves over its matched baseline on LIBERO-Mem.}
  Per-run strict success (\%) for four from-scratch backbones on sealed unseen3 (top) and pretrained $\pi_{0.5}$ VLA adaptation on official unseen (bottom, with Round~2 overshoot totals in the rightmost column).
  Across all 18 paired runs, \method wins every run by $+12.0$ to $+32.0$ pp while cutting Round~2 VLA overshoots in every run.}
  \label{tab:robot_perrun}
  \begin{tabular}{@{}lcccc@{}}
    \toprule
    Backbone / Round & Run 1 & Run 2 & Run 3 & Mean \\
    \midrule
    \multicolumn{5}{l}{\textbf{From-scratch robot policies on sealed unseen3 (Demos $\rightarrow$ \method)}} \\
    \memory & 24.3 $\rightarrow$ \textbf{43.3} & 23.7 $\rightarrow$ \textbf{37.7} & 26.7 $\rightarrow$ \textbf{40.0} & 24.9 $\rightarrow$ \textbf{40.3} \\
    \rowcolor{rowgray}
    PREM-style & 20.0 $\rightarrow$ \textbf{40.0} & 22.3 $\rightarrow$ \textbf{34.3} & 16.3 $\rightarrow$ \textbf{37.0} & 19.6 $\rightarrow$ \textbf{37.1} \\
    GRU & 16.7 $\rightarrow$ \textbf{39.3} & 9.3 $\rightarrow$ \textbf{41.3} & 14.7 $\rightarrow$ \textbf{27.7} & 13.6 $\rightarrow$ \textbf{36.1} \\
    \rowcolor{rowgray}
    Causal Attention & 12.3 $\rightarrow$ \textbf{26.0} & 16.3 $\rightarrow$ \textbf{32.7} & 9.7 $\rightarrow$ \textbf{32.3} & 12.8 $\rightarrow$ \textbf{30.3} \\
    \midrule
    \multicolumn{5}{l}{\textbf{$\pi_{0.5}$ VLA + frozen \memory on official unseen (Demo Cont. $\rightarrow$ Term. Align.)}} \\
    Round 2 (success) & 24.5 $\rightarrow$ \textbf{46.0} & 22.5 $\rightarrow$ \textbf{44.5} & 21.0 $\rightarrow$ \textbf{43.0} & 22.7 $\rightarrow$ \textbf{44.5} \\
    \rowcolor{rowgray}
    Round 2 (overshoots) & 84 $\rightarrow$ \textbf{33} & 99 $\rightarrow$ \textbf{30} & 97 $\rightarrow$ \textbf{48} & 280 $\rightarrow$ \textbf{111} \\
    Round 3 (success) & 38.5 $\rightarrow$ \textbf{50.5} & 25.5 $\rightarrow$ \textbf{46.0} & 32.0 $\rightarrow$ \textbf{49.5} & 32.0 $\rightarrow$ \textbf{48.7} \\
    \bottomrule
  \end{tabular}
\end{table}

\paragraph{Completion supervision transfers strongly to non-counting spatial tasks.}
Table~\ref{tab:robot_pertask}a breaks down sealed unseen3 performance across all ten LIBERO-Mem tasks.
On repeated tasks (T3--T6), \method raises strict success by +14.7 to +25.3 pp across all four architectures.
On 7-repeat T6, \memory achieves a 12$\times$ lift (1.1\% to 13.3\%, reaching 30.0\% on official unseen).
Completion supervision also produces large positive spillover on non-counting spatial tasks (T9--T10).
It lifts PREM-style by +23.9 pp (54.4\% to 78.3\%), GRU by +29.4 pp (32.8\% to 62.2\%), and causal attention by +13.9 pp (40.6\% to 54.4\%).
With counterexample-balanced training on validation, PREM-style T9--T10 climbs even higher from 35.0\% to 81.2\% (+46.2 pp).
Supervising subgoal completion sharpens general long-horizon memory beyond scalar counting.

\paragraph{\method surpasses strong RL, RWR, and explicit-state baselines with high sample efficiency.}
Table~\ref{tab:robot_main}b compares stronger ways of using identical evaluator feedback under matched rollout budgets (1$\times$ = 856--861 training rollouts per run; 4$\times$ RL expands rollout collection fourfold on the matched evaluation split).
\method reaches 58.7\% on validation and 49.3\% on official unseen, beating 1$\times$ Step-Reward RL (34.7\% / 31.5\%, +24.0 / +17.8 pp).
It also beats 4$\times$ RL (30.3\% / 29.8\%) and Masked RWR (32.7\% / 29.0\%, +26.0 / +20.3 pp).
Against explicit-state conditioning modeled after RMR-VLA, \method achieves 56.0\% versus 54.0\% and 53.5\% at zero deployment cost.
In Fig.~\ref{fig:robot_vla}b, just 25\% of the budget (219 of 861 states) reaches 56.7\% validation success (92\% of full gain; 97.7\% on T3--T6).
Fig.~\ref{fig:robot_vla}c shows broad stability across a 20$\times$ weight range ($\lambda \in [0.1, 2.0]$), peaking at 55.3\% ($\lambda = 1.0$).
Direct completion targets are more effective and sample-efficient than dense reward optimization.

\paragraph{Termination Alignment scales across three rounds of pretrained $\pi_{0.5}$ VLA adaptation.}
Tables~\ref{tab:robot_main}c, \ref{tab:robot_pertask}b, and~\ref{tab:robot_perrun} track pretrained $\pi_{0.5}$~\cite{pi05} with frozen \memory from its R0 origin (17.5\% unseen) across three rounds, where both continuation arms in each round start from the same aligned parent checkpoint under identical optimizer schedules.
In Round~1, Termination Alignment beats demonstration continuation by +10.0 pp (17.8\% to 27.8\%; PREM-style gains +10.3 pp).
Round~2 climbs by +21.8 pp (22.7\% to 44.5\%), and Round~3 adds +16.7 pp (32.0\% to 48.7\%), improving every independent run by +12.0 to +22.0 pp.
Across rounds, strict success rises 2.78$\times$ from 17.5\% (R0) to 48.7\% (R3), with T1--T2 reaching 77.5\% and 7-repeat T6 hitting 38.3\%.
Over-acting drops by 60\% in Round~2 (280 to 111) and 64\% in Round~3 (216 to 77), showing clean termination transfer to large VLAs.

\subsection{Deep Mechanism Analysis in Embodied Control}
\label{sec:robot_mechanism}

\begin{figure}[t]
  \centering
  \includegraphics[width=\textwidth]{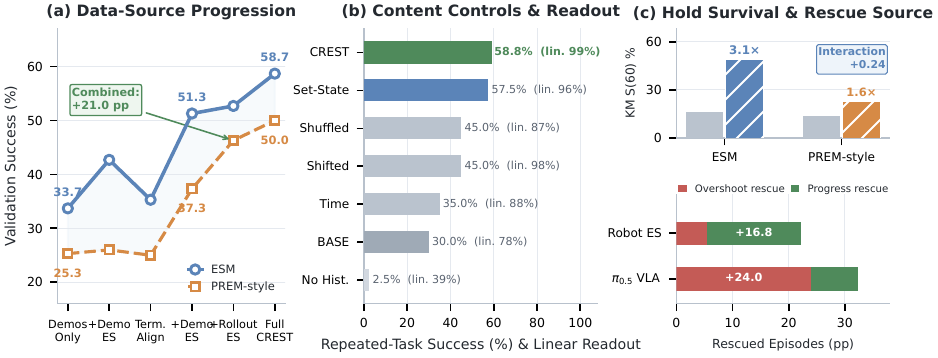}
  \caption{\textbf{Mechanism analysis links \method gains to combined supervision, genuine progress counting, physical hold stability, and regime-specific rescue on LIBERO-Mem.}
  (a) Validation strict success across demonstration, alignment, and event-supervision variants on \memory (blue) and PREM-style (orange), with the combined condition reaching 46.3\% on PREM-style ($+21.0$ pp over Demos Only).
  (b) Across seven matched content controls on \memory, \method ranks first in repeated-task success (58.8\%) and offline linear count readout (98.6\%, rounded to 99\%), outperforming time, shuffled, and shifted targets.
  (c) Top: Termination Alignment triples post-completion Kaplan-Meier hold survival $S(60)$ on \memory ($3.1\times$ vs.\ $1.6\times$ on PREM-style; $+0.24$ interaction). Bottom: paired rescue attribution separates overshoot rescue on pretrained $\pi_{0.5}$ VLA ($+24.0$ pp, red) from pre-completion progress rescue on from-scratch control ($+16.8$ pp, green).}
  \label{fig:mechanism_deep}
\end{figure}

\begin{table}[t]
  \centering
  \small
  \setlength{\tabcolsep}{8pt}
  \caption{\textbf{Controlled ablations isolate Event Supervision, Horizon Slicing, pause-invariant counting, and linear memory readout on LIBERO-Mem.}
  All four blocks compare matched evaluation states on \memory and PREM-style memory.
  Event Supervision drives $+20.0$ to $+27.7$ pp gains on identical frames, Horizon Slicing lifts shorter-goal stopping by $+30.0$ to $+37.0$ pp, count targets beat time progress across all pause regimes, and $K{-}1 \rightarrow K$ misreads drop by over $11\times$ as linear count readability nears 99\%.}
  \label{tab:ablation}
  \begin{tabular}{@{}llcc@{}}
    \toprule
    Study / Metric & Variant & \memory & PREM-style \\
    \midrule
    Same-frame 2$\times$2 & Original actions, no Event Sup. & 20.2\% & 6.8\% \\
    (600 eps/cell) & Term. Align. only & 21.5\% & 10.5\% \\
     & Event Sup. only & 42.3\% & \textbf{32.7\%} \\
     & \textbf{Term. Align. + Event Sup.} & \textbf{49.2\%} \upgain{+27.7} & 30.5\% \upgain{+20.0} \\
    \midrule
    Shorter-goal stop & Term. Align. + Event Sup. & 19.0\% & 4.0\% \\
    (100 eps/arm) & \textbf{+ Horizon Slicing} & \textbf{56.0\%} \upgain{+37.0} & \textbf{34.0\%} \upgain{+30.0} \\
    \midrule
    Variable pace & No pause (Time $\rightarrow$ Count) & 45.2 $\rightarrow$ \textbf{52.8\%} \upgain{+7.7} & 44.5 $\rightarrow$ \textbf{48.3\%} \upgain{+3.8} \\
    (600 eps/arm) & Light pause (Time $\rightarrow$ Count) & 43.7 $\rightarrow$ \textbf{53.0\%} \upgain{+9.3} & 44.0 $\rightarrow$ \textbf{48.2\%} \upgain{+4.2} \\
     & Heavy pause (Time $\rightarrow$ Count) & 40.5 $\rightarrow$ \textbf{49.3\%} \upgain{+8.8} & 42.7 $\rightarrow$ \textbf{47.0\%} \upgain{+4.3} \\
    \midrule
    Memory readout & $K-1 \rightarrow K$ misread ($\downarrow$) & 26.7 $\rightarrow$ \textbf{2.4\%} & 35.1 $\rightarrow$ \textbf{2.5\%} \\
    (closed-loop & Post-comp. count acc. ($\uparrow$) & 72.8 $\rightarrow$ \textbf{96.1\%} & 45.0 $\rightarrow$ \textbf{95.0\%} \\
    \& offline) & Offline linear count acc. ($\uparrow$) & 78.2 $\rightarrow$ \textbf{98.6\%} & 58.4 $\rightarrow$ \textbf{98.9\%} \\
    \bottomrule
  \end{tabular}
\end{table}

\paragraph{Data-source comparisons and controlled ablations isolate how each design contributes.}
Fig.~\ref{fig:mechanism_deep}a compares validation strict success across demonstration, alignment, and event-supervision variants (complete tables appear in Appendix~\ref{app:ablations}).
Demo-only Event Supervision lifts \memory from 33.7\% to 42.7\% (+9.0 pp; +15.2 pp unseen).
On PREM-style memory, the combined condition reaches 46.3\% validation success, a +21.0 pp gain over Demos Only.
In the matched-frame 2$\times$2 study (Table~\ref{tab:ablation}), adding Event Supervision atop Termination Alignment adds +27.7 pp on \memory and +20.0 pp on PREM-style.
When longer tasks request three completions at test time, Horizon Slicing lifts stopping from 19.0\% to 56.0\% (+37.0 pp) on \memory and 4.0\% to 34.0\% (+30.0 pp) on PREM-style.
Action Alignment and Event Supervision cooperate to solve both progress tracking and goal-conditioned stopping.

\paragraph{Content controls and variable-pace tests verify genuine event counting.}
Fig.~\ref{fig:mechanism_deep}b evaluates seven matched arms on \memory using full-episode permutation controls.
\method reaches 58.8\% repeated-task success (5 overshoots), beating BASE (+28.8 pp), Time (+23.8 pp), Shuffled (+13.8 pp), Shifted (+13.8 pp), No History (+56.3 pp), and Set-State (57.5\%).
Under variable-pace pauses (Table~\ref{tab:ablation}, third block), event counts beat time-progress targets on \memory across all three regimes: +7.7 pp with no pause, +9.3 pp with light pause, and +8.8 pp with heavy pause.
Offline linear probes fitted on frozen training memory states and evaluated on disjoint episodes lift count accuracy from 78.2\% to 98.6\% on \memory and 58.4\% to 98.9\% on PREM-style, while cutting closed-loop $K-1 \rightarrow K$ misreads from 26.7\% to 2.4\%.
Event Supervision teaches genuine, linearly decodable progress counts rather than temporal shortcuts.

\begin{figure}[t]
  \centering
  \includegraphics[width=\textwidth]{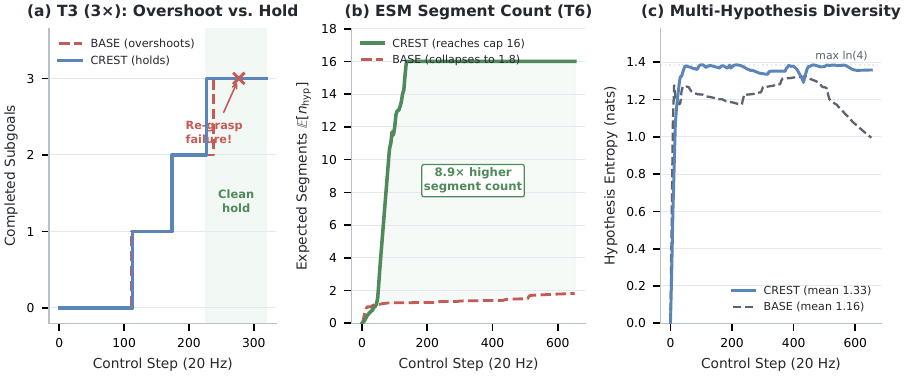}
  \caption{\textbf{Closed-loop \memory traces show clean post-completion holding, an $8.9\times$ higher expected segment count, and sustained hypothesis diversity.}
  (a) On 3-repeat T3, BASE (dashed red) reaches all three subgoals before re-grasping and failing at step~278 (red cross), whereas \method (solid blue) holds cleanly across the shaded completion window.
  (b) On 7-repeat T6, BASE collapses its expected latent segment count $\mathbb{E}[n_{\mathrm{hyp}}]$ (weighted expectation of $n_t^b$) to 1.8, whereas \method reaches the cap of 16 ($8.9\times$ higher).
  (c) Across the same long-horizon rollout, \method keeps posterior hypothesis entropy close to the $\ln(4)$ ceiling (mean 1.33 vs.\ 1.16 nats), preventing late-horizon collapse.}
  \label{fig:memory_traces}
\end{figure}

\paragraph{Hold survival and internal segment traces explain \memory's advantage.}
We measure post-completion hold survival via Kaplan-Meier (KM) $S(60)$ starting at the first verified completion of all $K$ subgoals, where failure is physical gripper closure within 60 control steps and intact episodes are right-censored (Fig.~\ref{fig:mechanism_deep}c, top).
Termination Alignment triples \memory hold survival from 0.16 to 0.49, whereas PREM-style rises from 0.14 to 0.23 (+0.24 architecture interaction; +0.35 on validation).
Removing \memory's segmentation under identical code drops alignment success by 9.7 pp, while ablating predictive evidence, multiple hypotheses, or archiving drops baseline validation from 33.0\% to 24.0\%, 25.7\%, and 28.0\%.
Closed-loop traces in Fig.~\ref{fig:memory_traces} show why: on T3, BASE re-grasps after 3/3 and fails at step 278 while \method holds cleanly; on 7-repeat T6, BASE collapses its expected latent segment count to 1.79 whereas \method reaches the cap of 16 (8.9$\times$ higher) with higher hypothesis entropy (1.33 vs. 1.16 nats).

\paragraph{Failure-family attribution clarifies regime roles and long-horizon scaling.}
Paired rescue analysis (Fig.~\ref{fig:mechanism_deep}c, bottom) reports the percentage of matched evaluation episodes where the baseline fails in a given failure family and \method succeeds.
On $\pi_{0.5}$ VLA, Termination Alignment delivers +24.0 pp directly by rescuing post-completion overshoots, whereas on from-scratch policies Event Supervision rescues both pre-completion progress failures (+16.8 pp on \memory, +17.2 pp on PREM-style) and overshoots.
Composing \method with contrastive memory shaping on \memory lifts repeated-task success another +8.8 pp (48.3\% to 57.1\%, cutting overshoots 74\%).
With counterexample-balanced batches on LIBERO-Mem repeated tasks, \method lifts \memory from 18.8\% to 48.1\% (+29.3 pp, overshoots 29 to 3) and PREM-style from 10.6\% to 38.8\% (+28.2 pp), scaling up to 7.0$\times$ on 7-repeat T6 (5.0\% to 35.0\%, and 30.0\% ranking first of eleven arms on a separate 200-episode held-out test split).

\subsection{Egocentric Procedural Understanding}
\label{sec:ego_results}

\begin{table}[t]
  \centering
  \caption{\textbf{\method surpasses published 2024--2026 baselines and matched causal controls on CaptainCook4D and HoloAssist at zero test-time cost.}
  All metrics are percentages (higher is better), except clean-step false-alarm spike counts (lower is better).
  (a) On CaptainCook4D Recording Split $\mathcal{R}$ test (109 recordings, 1,542 steps), our online DINOv2-reg model beats all five published offline clip encoders~\cite{cc4d} in AUROC (63.8\%) and gains $+12.7$ pp at Steps~15+.
  (b) On HoloAssist official validation (207 recordings, 17,904 steps), \method on frozen V-JEPA~2 ranks first of eight causal arms (68.4\% AUROC, exceeding PROVIA at 67.0\%) while cutting clean steps with score ${\ge}0.10$ by 55\% across four representative recordings; published baselines$^{\dagger}$~\cite{prego,mistsense,provia} use boundary-free DINOv2-S/14 with extra inference modules.}
  \label{tab:ego_main}
  \resizebox{\textwidth}{!}{%
  \begin{tabular}{@{}llcccccc@{}}
    \toprule
    \multicolumn{8}{l}{\textbf{(a) CaptainCook4D~\cite{cc4d} (NeurIPS 2024) Official Recording Split $\mathcal{R}$ Test}} \\
    \midrule
    Method & Venue / Backbone & Step AP & AUROC & R@0.5FA & Steps 10+ & Steps 15+ & Order Err. \\
    \midrule
    ImageBind-V~\cite{cc4d} (offline) & NeurIPS 2024 & -- & 54.1 & -- & -- & -- & -- \\
    X3D / SlowFast~\cite{cc4d} (offline) & NeurIPS 2024 & -- & 56.6 / 59.8 & -- & -- & -- & -- \\
    3D-ResNet / Omnivore~\cite{cc4d} (offline) & NeurIPS 2024 & -- & 62.4 / 63.0 & -- & -- & -- & -- \\
    \midrule
    No History (causal) & DINOv2-reg & 47.8 & 58.6 & 57.5 & 62.7 & 58.1 & 56.6 \\
    BASE (PREM-style~\cite{prem}, causal) & DINOv2-reg & 50.6 & 61.4 & 62.2 & 62.9 & 53.9 & 60.0 \\
    \rowcolor{crestblue}
    \textbf{\method (Ours, causal)} & DINOv2-reg & \textbf{52.0} \upgain{+1.4} & \textbf{63.8} \upgain{+2.4} & \textbf{66.1} \upgain{+4.0} & \textbf{69.3} \upgain{+6.4} & \textbf{66.6} \upgain{+12.7} & \textbf{63.1} \upgain{+3.1} \\
    \midrule
    \multicolumn{8}{l}{\textbf{(b) HoloAssist~\cite{holoassist} (ICCV 2023) Official Validation (207 Recordings, 17,904 Steps)}} \\
    \midrule
    Method & Venue / Backbone & Step AP & AUROC & ER F1 & Arm Rank & Clean Spikes & Test Cost \\
    \midrule
    Controlled PREGO$^{\dagger}$~\cite{prego} & CVPR 2024 & 5.7 & 54.0 & -- & -- & -- & extra LM \\
    MistSense-RGB$^{\dagger}$~\cite{mistsense} & ICCV 2025 & 10.5 & 62.5 & -- & -- & -- & Q-Former \\
    Causal-TCN$^{\dagger}$~\cite{provia} & 2026 & 11.1 & 63.3 & -- & -- & -- & causal TCN \\
    PROVIA$^{\dagger}$~\cite{provia} & 2026 & \textbf{13.1} & 67.0 & -- & -- & -- & automaton \\
    \midrule
    No History (causal) & V-JEPA~2 (2025) & 11.0 & 65.5 & 16.2 & 8 / 8 & -- & $+0$ \\
    BASE (PREM-style~\cite{prem}, causal) & V-JEPA~2 (2025) & 11.2 & 65.9 & 16.3 & 7 / 8 & 22 & $+0$ \\
    \rowcolor{crestblue}
    \textbf{\method (Ours, causal)} & V-JEPA~2 (2025) & \textbf{11.6} \upgain{+0.5} & \textbf{68.4} \upgain{+2.4} & \textbf{18.3} \upgain{+1.9} & \textbf{1 / 8} & \textbf{10} \downgain{55\%} & $\mathbf{+0}$ \\
    \bottomrule
  \end{tabular}}
\end{table}

\begin{figure}[t]
  \centering
  \includegraphics[width=\textwidth]{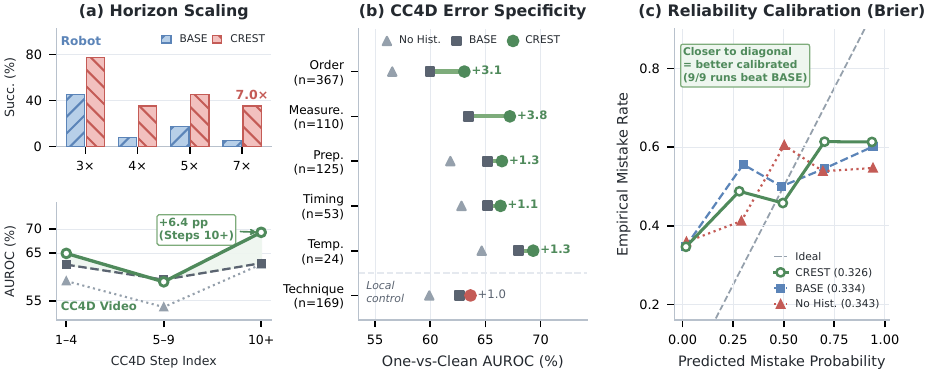}
  \caption{\textbf{Horizon scaling, error-type specificity, and probability calibration reveal why \method works across both domains.}
  (a) Gains widen sharply as task horizons lengthen, reaching a $7.0\times$ lift on 7-repeat robotic manipulation (top) and a $+6.4$ pp AUROC surge on CaptainCook4D Steps~10+ (bottom).
  (b) Decomposing CaptainCook4D mistakes by type shows the largest gains on progress-dependent Order ($+3.1$ pp) and Measurement ($+3.8$ pp) errors, while purely local Technique Errors (below the dashed separator) stay close to baseline.
  (c) On CaptainCook4D test, \method tracks the ideal calibration diagonal most closely with the lowest Brier score (0.326) and ECE (0.306) among all six matched arms.}
  \label{fig:mechanism}
\end{figure}

\begin{figure}[t]
  \centering
  \includegraphics[width=\textwidth]{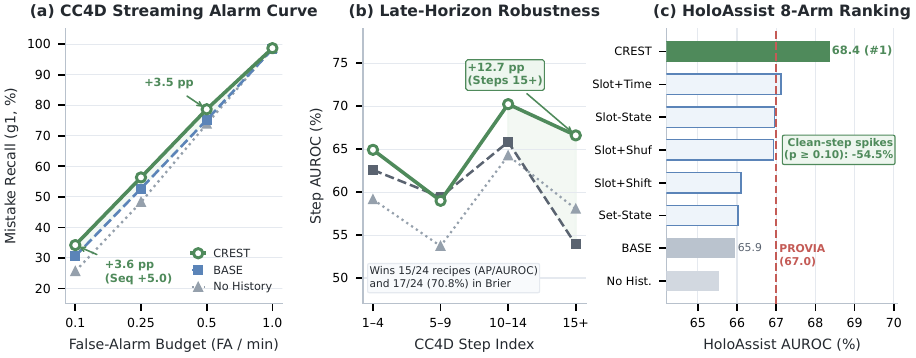}
  \caption{\textbf{\method boosts online streaming recall, resists extreme late-horizon drift, and ranks first of eight causal arms on HoloAssist.}
  (a) On CaptainCook4D streaming alarm curves (g1), \method raises mistake recall across false-alarm budgets, gaining $+3.6$ pp overall ($+5.0$ pp on sequential errors) at 0.1~FA/min and $+3.5$ pp at 0.5~FA/min.
  (b) Across step-index buckets, BASE collapses to 53.9\% AUROC at Steps~15+ while \method retains 66.6\% ($+12.7$ pp), winning 15/24 recipes in AP/AUROC and 17/24 (70.8\%) in Brier score.
  (c) On HoloAssist, \method (green) leads all seven matched causal controls at 68.4\% AUROC, exceeds published PROVIA (dashed red line, 67.0\%), and cuts high-score clean-step false-alarm spikes by 54.5\%.}
  \label{fig:ego_deep}
\end{figure}

\paragraph{\method surpasses published single-modality baselines and every matched control on CaptainCook4D.}
Tables~\ref{tab:ego_main}a and~\ref{tab:ego_controls}a evaluate online mistake detection on CaptainCook4D Split $\mathcal{R}$ test across all six matched arms.
\method ranks first in Step AP (52.0\%, +1.4 pp over BASE), AUROC (63.8\%, +2.4 pp), R@0.1FA (21.5\%), R@0.5FA (66.1\%, +4.0 pp), and out-of-fold ER F1 (46.8\% vs. 43.3\%).
It outperforms every corrupted-target control (Shuffled, Time-Progress, and Shifted counts) across all reported metrics in Table~\ref{tab:ego_controls}a.
Its causal AUROC surpasses all five published single-modality baselines in~\cite{cc4d} (54.1\% to 63.0\%, including Omnivore and 3D-ResNet).
Following the streaming alarm protocol (false-alarm budgets measured per minute of correct operation under zero-step grace $g_0$ or one-step grace $g_1$; Fig.~\ref{fig:ego_deep}a), \method lifts sequential $g_1$ R@0.1FA to 35.5\% (+5.0 pp over BASE) and raises after-first-mistake recall at 0.5 FA/min to 64.7\% ($g_0$) and 77.0\% ($g_1$).
Event Supervision strengthens both global ranking and online alarm recall without offline context.

\begin{table}[t]
  \centering
  \caption{\textbf{\method outperforms every corrupted-target and state-representation control across CaptainCook4D and HoloAssist.}
  All metrics are percentages ($\uparrow$) except Brier score and ECE, which are fractions ($\downarrow$).
  (a) On CaptainCook4D Split $\mathcal{R}$ test, \method ranks first among all six matched arms across all reported metrics, showing that true completion counts outperform shuffled, time-progress, and shifted targets.
  (b) On HoloAssist validation, \method leads all eight causal arms in mean Step AP (11.64\%), AUROC (68.36\%), and ER F1 (18.29\%), ranking first in AUROC and ER F1 in every independent run.}
  \label{tab:ego_controls}
  \resizebox{\textwidth}{!}{%
  \begin{tabular}{@{}lcccccccc@{}}
    \toprule
    \multicolumn{9}{l}{\textbf{(a) CaptainCook4D Official Recording Split $\mathcal{R}$ Test (109 recordings, 1,542 steps, frozen DINOv2-reg)}} \\
    \midrule
    Arm & Step AP $\uparrow$ & AUROC $\uparrow$ & R@0.1FA $\uparrow$ & R@0.5FA $\uparrow$ & ER F1@OOF $\uparrow$ & Steps 10+ $\uparrow$ & Steps 15+ $\uparrow$ & Brier / ECE $\downarrow$ \\
    \midrule
    No History & 47.78 & 58.60 & 16.69 & 57.52 & 41.01 & 62.65 & 58.14 & 0.343 / 0.323 \\
    BASE (PREM-style) & 50.63 & 61.37 & 20.33 & 62.15 & 43.26 & 62.89 & 53.90 & 0.334 / 0.321 \\
    Shuffled Count & 50.54 & 61.44 & 18.35 & 60.17 & 44.84 & 66.37 & 59.89 & 0.336 / 0.318 \\
    Time-Progress Count & 49.88 & 61.62 & 19.01 & 63.97 & 43.59 & 65.43 & 59.35 & 0.339 / 0.321 \\
    Shifted Trajectory Count & 50.47 & 61.99 & 17.52 & 62.31 & 46.78 & 65.19 & 61.32 & 0.334 / 0.318 \\
    \rowcolor{crestblue}
    \textbf{\method (Ours)} & \textbf{52.03} & \textbf{63.80} & \textbf{21.49} & \textbf{66.12} & \textbf{46.84} & \textbf{69.32} & \textbf{66.60} & \textbf{0.326 / 0.306} \\
    \midrule
    \multicolumn{9}{l}{\textbf{(b) HoloAssist Official Validation (207 recordings, 17,904 steps, frozen V-JEPA~2, two independent runs)}} \\
    \midrule
    Arm & \multicolumn{2}{c}{Step AP (Run 1 / Run 2 / Mean)} & \multicolumn{2}{c}{AUROC (Run 1 / Run 2 / Mean)} & \multicolumn{2}{c}{ER F1 (Run 1 / Run 2 / Mean)} & \multicolumn{2}{c}{AUROC Rank} \\
    \midrule
    No History & \multicolumn{2}{c}{11.63 / 10.46 / 11.04} & \multicolumn{2}{c}{66.12 / 64.95 / 65.53} & \multicolumn{2}{c}{16.69 / 15.69 / 16.19} & \multicolumn{2}{c}{8 / 8} \\
    BASE (PREM-style) & \multicolumn{2}{c}{11.57 / 10.75 / 11.16} & \multicolumn{2}{c}{65.95 / 65.92 / 65.94} & \multicolumn{2}{c}{16.66 / 16.03 / 16.34} & \multicolumn{2}{c}{7 / 8} \\
    Set-State Sup. & \multicolumn{2}{c}{11.90 / 10.68 / 11.29} & \multicolumn{2}{c}{66.25 / 65.79 / 66.02} & \multicolumn{2}{c}{16.75 / 16.69 / 16.72} & \multicolumn{2}{c}{6 / 8} \\
    Slot-State + Shift & \multicolumn{2}{c}{10.69 / 10.80 / 10.75} & \multicolumn{2}{c}{65.76 / 66.44 / 66.10} & \multicolumn{2}{c}{16.59 / 16.33 / 16.46} & \multicolumn{2}{c}{5 / 8} \\
    Slot-State + Shuffled & \multicolumn{2}{c}{11.39 / 10.96 / 11.18} & \multicolumn{2}{c}{67.12 / 66.73 / 66.93} & \multicolumn{2}{c}{16.86 / 16.55 / 16.70} & \multicolumn{2}{c}{4 / 8} \\
    Slot-State Alignment & \multicolumn{2}{c}{11.23 / 11.65 / 11.44} & \multicolumn{2}{c}{67.03 / 66.88 / 66.95} & \multicolumn{2}{c}{16.95 / 17.10 / 17.03} & \multicolumn{2}{c}{3 / 8} \\
    Slot-State + Time & \multicolumn{2}{c}{11.52 / 11.59 / 11.55} & \multicolumn{2}{c}{67.13 / 67.12 / 67.12} & \multicolumn{2}{c}{16.55 / 16.64 / 16.59} & \multicolumn{2}{c}{2 / 8} \\
    \rowcolor{crestblue}
    \textbf{\method (Ours)} & \multicolumn{2}{c}{\textbf{12.03 / 11.24 / 11.64}} & \multicolumn{2}{c}{\textbf{68.73 / 67.99 / 68.36}} & \multicolumn{2}{c}{\textbf{18.76 / 17.81 / 18.29}} & \multicolumn{2}{c}{\textbf{1 / 8 (all runs)}} \\
    \bottomrule
  \end{tabular}}
\end{table}

\paragraph{Mistake-detection gains increase at later procedure steps and hold across complex recipes.}
Stratifying all 1,542 CaptainCook4D test steps reveals strong horizon scaling (Fig.~\ref{fig:mechanism}a and Fig.~\ref{fig:ego_deep}b).
On Steps 10+ (575 steps), \method reaches 69.3\% AUROC, beating BASE by +6.43 pp and surpassing every control arm.
At later procedure steps (Steps 15+, 193 steps), BASE degrades to near-chance (53.9\% AUROC, 32.6\% AP), whereas \method maintains 66.6\% AUROC (+12.70 pp) and 40.5\% AP (+7.88 pp).
Table~\ref{tab:cc4d_recipes} highlights representative per-recipe improvements: across all 24 recipes, \method beats BASE on 15/24 in AP and AUROC and 17/24 (70.8\%) in Brier score, with strong gains on long 17--24 step recipes (Recipes 23, 16, 25, and 20 gain +8.1 to +11.3 pp AUROC; complete 24-recipe waterfall appears in Appendix~\ref{app:visuals}).
Progress supervision protects causal memory precisely when long-horizon visual drift overwhelms baseline models.

\paragraph{Improvements target sequential order errors, single-tag mistakes, and calibration.}
Decomposing CaptainCook4D mistakes by error type (one-vs-clean AUROC per tag; multi-tag steps counted in each assigned category) highlights clean mechanism specificity (Fig.~\ref{fig:mechanism}b).
\method improves all six major categories, led by Order Errors (+3.12 pp over BASE; +6.54 pp over No History; +2.79 and +3.37 pp over shuffled and time controls).
Measurement Errors rise by +3.76 pp, while purely local Technique Errors remain near baseline.
On single-tag mistakes ($n = 389$), \method beats all five controls in AUROC (+2.69 to +5.40 pp).
It also achieves the best probability calibration across all six arms (Fig.~\ref{fig:mechanism}c and Table~\ref{tab:ego_controls}a): lowest Brier score (0.326 vs. 0.334), lowest ECE (0.306 vs. 0.321), and widest Error--Clean separation (+12.2 vs. +11.4).
Event Supervision sharpens sequential progress tracking rather than acting as generic regularization.

\begin{table}[t]
  \centering
  \caption{\textbf{One zero-overhead completion-count objective transfers across visual encoders and procedural video tasks on CaptainCook4D.}
  All metrics are percentages ($\uparrow$) with gains measured against BASE (mistake detection) or behavior cloning (BC, next-step anticipation).
  \method improves mistake detection atop both frozen DINOv2-reg ($+2.9$ pp AP, $+3.0$ pp AUROC) and V-JEPA~2 ($+5.3$ pp AP, $+4.9$ pp AUROC), and transfers to next-step anticipation ($+3.4$ pp Top-1, $+5.0$ pp Macro Top-5, and higher END recall), surpassing richer set-state supervision.}
  \label{tab:ego_cross}
  \resizebox{\textwidth}{!}{%
  \begin{tabular}{@{}llccccc@{}}
    \toprule
    Benchmark / Task & Encoder & Method & Primary Metric 1 & Primary Metric 2 & Operating Metric & Gain vs. BASE \\
    \midrule
    \multirow{3}{*}{CC4D Mistake Val (62 recs)} & \multirow{3}{*}{DINOv2-reg} & No History & AP 44.3 & AUROC 59.1 & R@0.5FA 61.2 / F1 48.8 & -- \\
     & & BASE & AP 44.9 & AUROC 61.4 & R@0.5FA 65.7 / F1 46.6 & -- \\
     & & \textbf{\method} & \textbf{AP 47.8} & \textbf{AUROC 64.4} & \textbf{R@0.5FA 69.8 / F1 53.4} & \upgain{+2.9 AP / +3.0 AUC} \\
    \midrule
    \multirow{3}{*}{CC4D Mistake Val (62 recs)} & \multirow{3}{*}{V-JEPA~2} & No History & AP 40.3 & AUROC 54.6 & R@0.1FA 10.0 / R@0.5FA 57.3 & -- \\
     & & BASE & AP 40.3 & AUROC 55.0 & R@0.1FA 9.3 / R@0.5FA 55.8 & -- \\
     & & \textbf{\method} & \textbf{AP 45.5} & \textbf{AUROC 59.9} & \textbf{R@0.1FA 13.9 / R@0.5FA 61.1} & \upgain{+5.3 AP / +4.9 AUC} \\
    \midrule
    \multirow{3}{*}{CC4D Next-Step Anticipation} & \multirow{3}{*}{DINOv2-reg} & Behavior Cloning (BC) & Top-1 16.5 & Macro Top-5 55.5 & END Recall 77.3 & -- \\
     & & Set-State Sup. & Top-1 19.6 & Macro Top-5 59.9 & END Recall 80.7 & \upgain{+3.1 Top-1} \\
     & & \textbf{\method} & \textbf{Top-1 19.8} & \textbf{Macro Top-5 60.6} & \textbf{END Recall 81.1} & \upgain{+3.4 Top-1 / +5.0 Top-5} \\
    \bottomrule
  \end{tabular}}
\end{table}

\begin{table}[t]
  \centering
  \small
  \setlength{\tabcolsep}{10pt}
  \caption{\textbf{\method delivers large, consistent gains across long and complex CaptainCook4D recipes.}
  Representative test recipes (formatted as \emph{BASE $\rightarrow$ \method}) show simultaneous improvements in Step AP, AUROC, and Brier calibration, including $+8.1$ to $+11.3$ pp AUROC gains on 17--24 step procedures.
  Across all 24 test recipes, \method beats BASE on 15/24 in AP and AUROC and on 17/24 (70.8\%) in Brier score.}
  \label{tab:cc4d_recipes}
  \begin{tabular}{@{}lcccc@{}}
    \toprule
    Recipe (Avg. Steps) & Step AP (\%) & AUROC (\%) & Brier ($\downarrow$) & AUROC Gain \\
    \midrule
    Recipe 23 (24.2) & 35.1 $\rightarrow$ \textbf{41.6} & 42.5 $\rightarrow$ \textbf{53.8} & 0.406 $\rightarrow$ \textbf{0.384} & \upgain{+11.3 pp} \\
    \rowcolor{rowgray}
    Recipe 16 (21.8) & 65.6 $\rightarrow$ \textbf{71.7} & 66.6 $\rightarrow$ \textbf{74.8} & 0.332 $\rightarrow$ \textbf{0.322} & \upgain{+8.3 pp} \\
    Recipe 25 (17.6) & 49.6 $\rightarrow$ \textbf{53.3} & 50.5 $\rightarrow$ \textbf{58.9} & 0.366 $\rightarrow$ \textbf{0.361} & \upgain{+8.3 pp} \\
    \rowcolor{rowgray}
    Recipe 20 (17.4) & 58.2 $\rightarrow$ \textbf{65.6} & 55.0 $\rightarrow$ \textbf{63.0} & 0.431 $\rightarrow$ \textbf{0.391} & \upgain{+8.1 pp} \\
    Recipe 18 (12.6) & 45.4 $\rightarrow$ \textbf{52.1} & 50.1 $\rightarrow$ \textbf{59.2} & 0.370 $\rightarrow$ \textbf{0.329} & \upgain{+9.1 pp} \\
    \rowcolor{rowgray}
    Recipe 12 (9.0) & 38.4 $\rightarrow$ \textbf{47.6} & 50.3 $\rightarrow$ \textbf{65.9} & 0.176 $\rightarrow$ \textbf{0.146} & \upgain{+15.5 pp} \\
    Recipe 8 (6.2) & 49.7 $\rightarrow$ \textbf{64.7} & 48.0 $\rightarrow$ \textbf{77.3} & 0.358 $\rightarrow$ \textbf{0.274} & \upgain{+29.3 pp} \\
    \bottomrule
  \end{tabular}
\end{table}

\paragraph{\method leads all eight arms on HoloAssist and transfers across encoders and tasks.}
Tables~\ref{tab:ego_main}b and~\ref{tab:ego_controls}b evaluate HoloAssist (median 63 steps per video) atop frozen V-JEPA~2~\cite{vjepa2}.
\method achieves the highest mean Step AP (11.64\%) and ranks first of all eight causal arms in both AUROC (68.36\%, +2.42 pp over BASE) and ER F1 (18.29\% vs. 16.34\%, +11.9\% relative) in both independent runs.
Its 68.4\% AUROC exceeds published 2024--2026 online detectors on the same 207 recordings, including PREGO (54.0\%), MistSense-RGB (62.5\%), Causal-TCN (63.3\%), and PROVIA (67.0\%).
Across four representative HoloAssist validation recordings (\texttt{R0027}, \texttt{R029}, \texttt{R033}, and \texttt{R073}), \method cuts mean clean-step error probability by 22.9\% and reduces clean steps with score ${\ge}0.10$ from 22 to 10 (54.5\%; Fig.~\ref{fig:ego_deep}c).
Table~\ref{tab:ego_cross} shows cross-encoder and cross-task transfer: on CaptainCook4D with V-JEPA~2 it gains +5.3 pp AP and +4.9 pp AUROC (+50\% relative R@0.1FA), while on next-step anticipation it beats behavior cloning (BC) by +3.4 pp top-1 and +5.0 pp macro top-5, outperforming richer set-state labels.
Across all nine independent mistake-detection runs (four CaptainCook4D DINOv2-reg val, one test, two CaptainCook4D V-JEPA~2 val, and two HoloAssist V-JEPA~2 val), \method beats BASE every time in both AP and AUROC.

\subsection{Qualitative Analysis, Deployment Cost, and Structural Trade-Offs}
\label{sec:qual_overhead_scope}

\begin{figure}[t]
  \centering
  \includegraphics[width=0.96\textwidth]{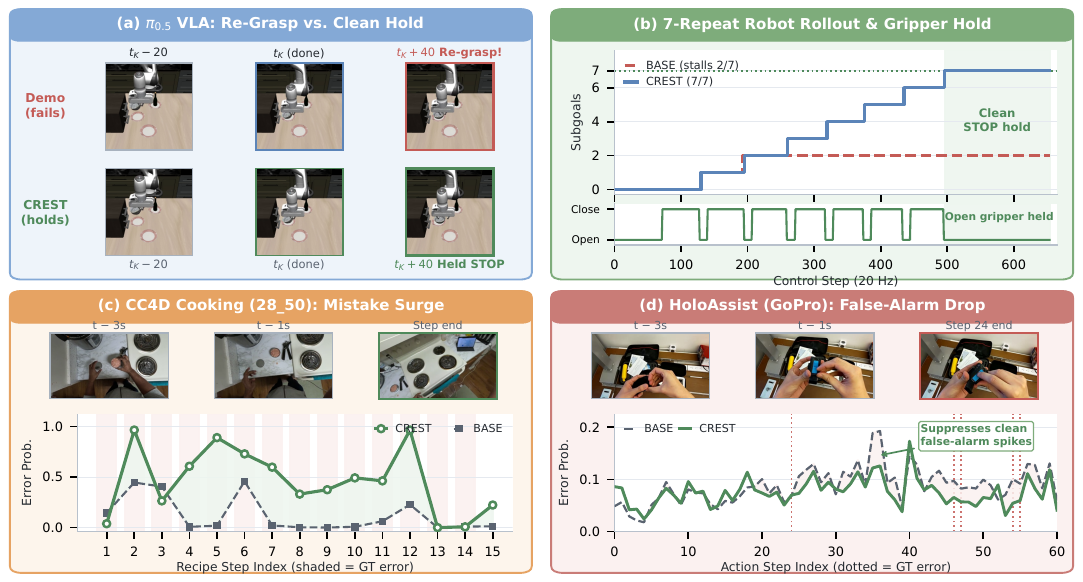}
  \caption{\textbf{Dual-domain qualitative trajectories show clean post-completion holding in robotics and sharp, well-calibrated mistake detection in egocentric video.}
  (a) From identical LIBERO-Mem initial states, demo-continued $\pi_{0.5}$ re-grasps the completed bowl at $t_K{+}40$ (red border), whereas Termination Alignment holds \texttt{STOP} cleanly (green border).
  (b) On 7-repeat T6, BASE (dashed red) stalls at 2/7 subgoals while \method (solid blue) completes all 7/7 cycles and locks the gripper open (bottom trace).
  (c) On CaptainCook4D recording \texttt{28\_50}, \method (green) surges on shaded ground-truth mistake steps where BASE (dashed grey) stays flat, while remaining near zero on clean steps.
  (d) On HoloAssist \texttt{R0027-12-GoPro}, \method suppresses clean-step false-alarm spikes seen in BASE while preserving sensitivity on dotted ground-truth errors.}
  \label{fig:qualitative}
\end{figure}

\begin{figure}[t]
  \centering
  \includegraphics[width=0.86\textwidth]{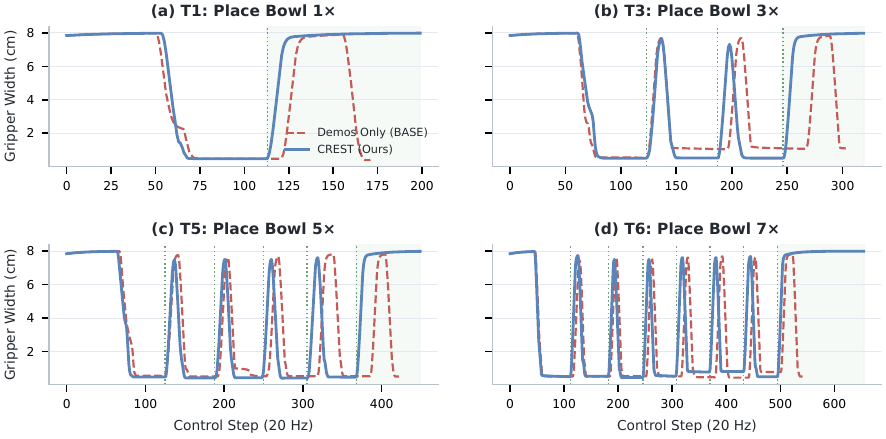}
  \caption{\textbf{Closed-loop gripper-width waveforms show rhythmic multi-cycle execution and immediate open-gripper stopping across 1$\times$ to 7$\times$ horizons.}
  Panels (a)--(d) plot 20~Hz gripper width (cm) on LIBERO-Mem tasks T1, T3, T5, and T6; vertical dotted lines mark verified completions for \method (solid blue) and green shading denotes the post-completion hold window.
  Across every horizon, Demos Only (BASE, dashed red) plunges back to a closed re-grasp right after the final placement, whereas \method locks flat at 8.0~cm open gripper immediately after the $K$-th completion.}
  \label{fig:gripper_waveforms}
\end{figure}

\begin{table}[t]
  \centering
  \caption{\textbf{Removing the training-only Event Probe yields exact zero deployment overhead across all five profiled networks.}
  Measured via PyTorch \texttt{FlopCounterMode} for batch size~1 on 8-step robot histories and 64-step video streams for the policy and causal memory heads atop frozen visual encoders.
  Trainable Params counts learnable weights, while Inf. Params counts full deployed state-dict entries (including registered buffers); discarding the 4.6K--13.3K Event Probe yields identical inference parameters ($\Delta\text{Params} = 0$) and FLOPs ($\Delta\text{FLOPs} = 0$), exact output parity (max abs. diff 0.0), and matched wall-clock latency (0.991--1.008$\times$).}
  \label{tab:overhead}
  \resizebox{\textwidth}{!}{%
  \begin{tabular}{@{}lrrrrrrr@{}}
    \toprule
    Profiled Network & Trainable Params & Dropped Probe & Inf. Params & Inf. FLOPs & $\Delta$Params / $\Delta$FLOPs & Max Abs. Diff & Wall Ratio \\
    \midrule
    \memory (LIBERO-Mem) & 30,219,336 & 4,617 & 30,615,657 & 9,667,637,248 & \textbf{0 / 0} & 0.0 & 0.998$\times$ \\
    \rowcolor{rowgray}
    PREM-style (LIBERO-Mem) & 29,068,807 & 4,617 & 29,465,127 & 3,640,139,776 & \textbf{0 / 0} & 0.0 & 1.008$\times$ \\
    CC4D Causal Net (DINOv2, 768-d) & 3,023,873 & 13,338 & 3,023,873 & 385,908,736 & \textbf{0 / 0} & 0.0 & 0.991$\times$ \\
    \rowcolor{rowgray}
    Video Causal Net (V-JEPA~2, 2048-d) & 3,681,793 & 13,338 & 3,681,793 & 469,794,816 & \textbf{0 / 0} & 0.0 & 0.998$\times$ \\
    IndustReal PSR Net (DINOv2, 768-d) & 3,029,270 & 6,156 & 3,029,270 & 386,596,864 & \textbf{0 / 0} & 0.0 & 1.003$\times$ \\
    \bottomrule
  \end{tabular}}
\end{table}

\paragraph{Qualitative trajectories and gripper waveforms show clean termination and sharp error localization.}
Figure~\ref{fig:qualitative} pairs real control rollouts with streaming video timelines, while Fig.~\ref{fig:gripper_waveforms} compares 20~Hz closed-loop gripper-width waveforms across 1$\times$, 3$\times$, 5$\times$, and 7$\times$ horizons (additional egocentric frames appear in Appendix~\ref{app:visuals}).
On $\pi_{0.5}$ VLA control (Fig.~\ref{fig:qualitative}a), demonstration continuation re-grasps the completed bowl at $t_K + 40$, whereas Termination Alignment holds open steadily until episode end.
Across every repetition horizon from T1 to T6 (Fig.~\ref{fig:gripper_waveforms}), BASE plunges back into a post-completion re-grasp right after the final placement peak, whereas \method locks flat at an 8.0~cm open-gripper \texttt{STOP} hold immediately after the $K$-th completion.
On CaptainCook4D (Fig.~\ref{fig:qualitative}c), \method fires sharply on ground-truth mistake steps (steps 2, 4--7, 12) where BASE stays near zero, while on HoloAssist (Fig.~\ref{fig:qualitative}d) it suppresses clean-step false-alarm surges.
Qualitative trajectories across both domains align directly with the quantitative accuracy and calibration gains.

\paragraph{Removing the Event Probe yields exact zero deployment overhead.}
Table~\ref{tab:overhead} profiles deployment parity across all five networks using PyTorch \texttt{FlopCounterMode}.
\method adds no inference parameters or FLOPs to the same backbone and task head.
Removing the 4.6K--13.3K parameter Event Probe (under 0.44\% of model size) from a trained checkpoint leaves its task outputs numerically identical (maximum difference 0.0) at 0.991--1.008$\times$ wall-clock latency.

\paragraph{Monotonic versus reversible multi-slot procedures.}
On IndustReal PSR~\cite{industreal} (19 monotonic assembly and 13 reversible maintenance videos), \method cuts assembly delay by 10.5~s versus BASE (38.1~s vs. 48.6~s) and beats shuffled counts by +6.9 pp F1 and +10.2 pp Procedure Order Similarity (POS), while pure-RGB F1 (72.1\%--73.9\%) exceeds STORM-PSR RGB-only (50.6\% F1, 14.2~s delay)~\cite{stormpsr}.
With non-monotonic disassembly included, slot-state alignment preserves ordering quality (49.9\% overall POS, 55.7\% assembly), showing that reversible procedures benefit from slot-level supervision.

\paragraph{Single-state write-gating versus multi-hypothesis archiving.}
Freezing a 384-d write-gated progress subspace inside single-state PREM-style memory cuts overshoots by 62.5\% (16 to 6) and shrinks run-to-run standard deviation (SD) 3.18$\times$ ($\pm 13.8\%$ to $\pm 4.3\%$).
Locking half of a single recurrent vector reduces working-memory bandwidth, raising mid-episode stalls from 29 to 41 episodes and highlighting why \memory's dedicated closed-segment archive avoids this trade-off.

\paragraph{Implications for VLA and video foundation models.}
Dual-domain results point to a direct training principle for embodied foundation models: scaling visual encoders or memory capacity improves perception, yet recurring scenes induce progress blindness unless training separates completed milestones from failed attempts.
Because \method relies on completion-aligned targets and a removable training probe, it integrates cleanly into pretrained VLAs, world-action models, and streaming video encoders with zero deployment latency.

\section{Conclusion}
\label{sec:conclusion}

We presented \method, a unified completion-guided training framework addressing visual-progress aliasing across robotic manipulation, pretrained VLA adaptation, and egocentric procedural video understanding.
By coupling Action Alignment with Event Supervision and our Event-Segmented Memory (\memory), \method teaches policies both when to preserve a finished result and how to track completed subgoals at zero test-time inference cost.
Extensive evaluations span four robotic memory backbones, three $\pi_{0.5}$ VLA rounds, and two egocentric mistake-detection benchmarks across two visual encoders.
Across both domains, \method improves robotic manipulation success and egocentric mistake detection, with additional gains on non-counting spatial tasks and later video steps.

\paragraph{Future directions.}
Three natural directions remain open.
First, extending event supervision from task evaluators and step annotations to weakly supervised or automatically discovered milestones would broaden deployment to unlabeled demonstrations.
Second, pairing completion-aligned supervision with stronger contact-rich low-level policies can further reduce physical grasp errors before the first completed subgoal.
Third, generalizing scalar progress tracking to structured slot-level supervision and joint end-to-end VLA adaptation is promising for reversible multi-slot procedures.

\clearpage
{\small
\bibliographystyle{ieeenat_fullname}
\bibliography{references}}

\clearpage
\appendix
\renewcommand{\thetable}{A\arabic{table}}
\renewcommand{\thefigure}{A\arabic{figure}}
\renewcommand{\theequation}{A\arabic{equation}}
\setcounter{table}{0}
\setcounter{figure}{0}
\setcounter{equation}{0}
\makeatletter
\setlength{\@fptop}{0pt}
\makeatother
\section*{Appendix}

This appendix provides the unified \method training algorithm and complete domain hyperparameters (Appendix~\ref{app:algo}), extended quantitative ablations covering data-source progression, event-weight sensitivity, interaction budget efficiency, and paired bootstrap significance (Appendix~\ref{app:ablations}), and extended real-frame egocentric case studies, 24-recipe breakdowns, and closed-loop trace schemas (Appendix~\ref{app:visuals}).

\section{Unified Training Algorithm and Domain Configurations}
\label{app:algo}

Figure~\ref{alg:crest} summarizes the unified \method training and zero-overhead deployment procedure across robotic manipulation, pretrained $\pi_{0.5}$ VLA adaptation, and streaming egocentric video understanding.
Stage~1 (\emph{Action Alignment}) collects rollouts on training initial states, locates the verified $K$-th completion step $t_K = s_K$ and first post-completion gripper closure $t_{\mathrm{close}}$ via Eq.~\eqref{eq:close}, relabels actions on $[t_K, t_{\mathrm{close}})$ to $a_{\mathrm{STOP}}$ (\emph{Termination Alignment}), and slices shorter-goal prefixes at $t_m$ ($m < K$) in the from-scratch robotic setting (\emph{Horizon Slicing}).
Stage~2 (\emph{Event Supervision}) attaches a linear Event Probe $g_\psi$ to causal memory $M_\phi$ (\memory, PREM-style, GRU, or causal attention) and optimizes task and completion losses with decoupled gradient clipping ($C=1.0$).
In robotic counterexample mode, failed rollouts enter a dedicated microbatch with detached visual encoder gradients and zero action loss so progress boundaries sharpen without corrupting action cloning.
Stage~3 discards $g_\psi$ at deployment, preserving exact inference parameters and FLOPs.

\begin{figure}[t]
  \centering
  \small
  \begin{tabular}{@{}p{0.96\textwidth}@{}}
    \toprule
    \textbf{Algorithm 1:} Unified \method Training \& Zero-Cost Deployment \\
    \midrule
    \textbf{Input:} Training demos/videos $\mathcal{D}$; causal memory $M_\phi$ (\memory, PREM-style, GRU, or Attn); task head $f_\theta$; linear Event Probe $g_\psi$; weight $\lambda$; clip norm $C=1.0$. \\[3pt]
    \textbf{1. Action Alignment (Robotic Control \& Pretrained VLA):} \\
    \hspace{1.2em} Roll out current policy on training initial states; retain successes. \\
    \hspace{1.2em} \textbf{for} each failed rollout reaching all $K$ subgoals \textbf{do} \\
    \hspace{2.4em} Find $t_K = s_K$ and first gripper closure $t_{\mathrm{close}}$ via Eq.~\eqref{eq:close}. \\
    \hspace{2.4em} Relabel $[t_K, t_{\mathrm{close}})$ to $a_{\mathrm{STOP}}$ (\emph{Termination Alignment}). \\
    \hspace{1.2em} \textbf{if} from-scratch robotic control \textbf{then} \\
    \hspace{2.4em} \textbf{for} each sibling target $m < K$ on demos and rollouts \textbf{do} \\
    \hspace{3.6em} Slice $[0, t_{\mathrm{close}})$ at $t_m$, set $q(m)$ and $a_{\mathrm{STOP}}$ (\emph{Horizon Slicing}). \\
    \hspace{2.4em} Add remaining failed rollouts to counterexample buffer $\mathcal{B}_{\mathrm{cx}}$. \\[3pt]
    \textbf{2. Unified Training Loop (Robot, VLA, \& Egocentric Video):} \\
    \hspace{1.2em} \textbf{for} step $= 1, \ldots, N$ \textbf{do} \\
    \hspace{2.4em} Sample minibatch $\mathcal{B}$; encode causal memory $h_t = M_\phi(o_{0:t})$. \\
    \hspace{2.4em} Compute primary task loss $\mathcal{L}_{\mathrm{task}}(f_\theta(o_{0:t}, h_t), y_t)$. \\
    \hspace{2.4em} \textbf{if} pretrained VLA adaptation \textbf{then} \\
    \hspace{3.6em} Freeze $M_\phi$; clip $\nabla \mathcal{L}_{\mathrm{task}}$ to norm $C$; update VLA \& proj.\ $\theta$. \\
    \hspace{2.4em} \textbf{else} (Event Supervision enabled) \\
    \hspace{3.6em} Compute $\mathcal{L}_{\mathrm{event}}$ via mixture NLL or pooled linear CE. \\
    \hspace{3.6em} \textbf{if} robot counterexample microbatch enabled \textbf{then} \\
    \hspace{4.8em} Sample 4 failed rollouts $\mathcal{B}' \subset \mathcal{B}_{\mathrm{cx}}$; detach encoder. \\
    \hspace{4.8em} Evaluate pooled-state CE on $\mathcal{B} \cup \mathcal{B}'$ with $\mathcal{L}_{\mathrm{task}}(\mathcal{B}') = 0$. \\
    \hspace{3.6em} Clip $\nabla \mathcal{L}_{\mathrm{task}}$, $\nabla (\lambda \mathcal{L}_{\mathrm{event}})$ separately to $C$; step $(\phi,\theta,\psi)$. \\[3pt]
    \textbf{3. Zero-Overhead Deployment:} \\
    \hspace{1.2em} Drop Event Probe $g_\psi$; run $f_\theta(o_{0:t}, M_\phi(o_{0:t}))$ ($+0$ params/FLOPs). \\
    \bottomrule
  \end{tabular}
  \caption{\textbf{Unified \method training and zero-overhead deployment algorithm.}
  Stage~1 builds completion-aligned stopping targets, horizon-sliced prefixes, and a counterexample buffer for robotic control and VLA adaptation.
  Stage~2 applies the same Event Supervision loop across control and egocentric video with decoupled gradient clipping, and Stage~3 discards the Event Probe $g_\psi$ for exact zero deployment overhead.}
  \label{alg:crest}
\end{figure}

\begin{table}[h!]
  \centering
  \caption{\textbf{Unified instantiation of \method across robotic control, pretrained VLA adaptation, and egocentric video.}
  Each domain pairs its native causal backbone with verified completion targets $c_t$ and the relevant subset of Action Alignment (Design~1) and Event Supervision (Design~2) at $+0$ test-time parameter and FLOP cost.}
  \label{tab:supp_instantiation}
  \resizebox{\textwidth}{!}{%
  \small
  \setlength{\tabcolsep}{7pt}
  \begin{tabular}{@{}llllc@{}}
    \toprule
    Domain / Setting & Backbone & Event Target $c_t$ & Active Designs & Test $\Delta$ \\
    \midrule
    Robot Control (LIBERO-Mem) & \memory / PREM / GRU / Attn & Subgoal count & Design 1 + 2 (+ CX microbatch) & $+0$ \\
    \rowcolor{rowgray}
    Pretrained VLA (LIBERO-Mem) & $\pi_{0.5}$ + frozen \memory & Final event $t_K$ & Design 1 (Term. Align.) & $+0$ \\
    Ego Video (CaptainCook4D) & DINOv2-reg + causal mem. & Clean done step count & Design 2 (Event Sup.) & $+0$ \\
    \rowcolor{rowgray}
    Ego Video (HoloAssist) & V-JEPA~2 + causal mem. & Coarse step pair count & Design 2 (Event Sup.) & $+0$ \\
    \bottomrule
  \end{tabular}}
\end{table}

\begin{table}[t]
  \centering
  \caption{\textbf{Complete training configurations and hyperparameters across all five evaluated settings.}
  All causal memories consume causal frozen RGB features during training and deployment, with decoupled gradient clipping ($C=1.0$) applied whenever counterexample or auxiliary event losses are active.}
  \label{tab:supp_hparams}
  \resizebox{\textwidth}{!}{%
  \begin{tabular}{@{}llllll@{}}
    \toprule
    Setting & Visual Encoder & Memory Backbone & Optimization & Batch / Horizon & Event Loss $\lambda$ \\
    \midrule
    Robot From-Scratch & Frozen DINOv2-reg & \memory ($B=4$, $d=512$), & AdamW, lr $3\times 10^{-4}$, wd 0.01, & 16 eps/step, 20~Hz ctrl, & $\lambda = 0.5$ \\
    (LIBERO-Mem) & ViT-B/14 (2 views) & PREM-style, GRU, Attn & 8,000 steps, warmup 1,000, clip 1.0 & 5~Hz history, chunk 8 & (mixture NLL) \\
    \addlinespace[2pt]
    Robot Counterexample & Frozen DINOv2-reg & \memory ($B=4$), & AdamW, lr $3\times 10^{-4}$, 8,000 steps, & 16 orig + 4 CX eps/step, & $\lambda = 0.5$ \\
    (LIBERO-Mem) & ViT-B/14 (2 views) & PREM-style & warmup 400, min lr 0.1$\times$, decoupled clip & detached encoder on CX & (pooled CE) \\
    \addlinespace[2pt]
    $\pi_{0.5}$ VLA Adaptation & Pretrained $\pi_{0.5}$ + & Frozen \memory MAP token & Full FT (no LoRA), AdamW peak lr $10^{-5}$, & Eff. batch 32 (8$\times$4), & Design~1 only \\
    (LIBERO-Mem) & Linear+LN projector & (512 $\rightarrow$ 1024 dim) & 2,000 steps/round, warmup 100, clip 1.0 & action chunk 50 (exec 10) & (Term. Align.) \\
    \addlinespace[2pt]
    CaptainCook4D & Frozen DINOv2-reg & Causal GRUCell & AdamW, lr $3\times 10^{-4}$, wd 0.01, & 8 recs/batch, chunk 512, & $\lambda = 0.5$ \\
    (Split $\mathcal{R}$ Test) & ViT-B/14 (768-d) & ($d = 512$, 5~Hz $\rightarrow$ 1~Hz) & 20 epochs, decoupled clip 1.0 & 5-fold OOF thresholds & (step count CE) \\
    \addlinespace[2pt]
    HoloAssist & Frozen V-JEPA~2 & Causal GRUCell & AdamW, lr $3\times 10^{-4}$, wd 0.01, & 16 recs/batch, chunk 512, & $\lambda = 0.25$ \\
    (Official Val) & ViT-L/16 (2048-d) & ($d = 512$, 1~Hz past 2s) & 15 epochs, decoupled clip 1.0 & 17,904 eval steps & (coarse count CE) \\
    \bottomrule
  \end{tabular}}
\end{table}

Tables~\ref{tab:supp_instantiation} and~\ref{tab:supp_hparams} detail the exact domain instantiations, visual encoders, memory architectures, optimizer schedules, batch and horizon settings, and event-loss weights used in Section~\ref{sec:experiments}.
For LIBERO-Mem from-scratch policies, we extract 17 tokens per camera view (classification token CLS plus $4\times 4$ pooled patches, 768-d) from frozen DINOv2-reg ViT-B/14 at $224\times 224$ resolution and train with auxiliary next-feature and world-model prediction horizons $[4, 16, 48]$, selecting checkpoints by validation action L1 loss.
For $\pi_{0.5}$ VLA adaptation, each round continues from the matched parent checkpoint for 2,000 steps under cosine learning-rate decay from $1\times 10^{-5}$ to $2.5\times 10^{-6}$ (effective batch 32, action chunk 50 with 10 steps executed per replan).

For CaptainCook4D and HoloAssist, all visual features are causal (past frames only, zero test-time normalization).
On CaptainCook4D, the completion count $c_t$ tracks distinct earlier steps completed without errors; on HoloAssist, $c_t$ counts distinct completed coarse verb-noun action pairs incremented at each annotated step-end boundary.
Step mistake probabilities are read from the causal memory state at the annotated step-end boundary, and binary error-recognition F1 thresholds are tuned on recording-disjoint 5-fold training splits by maximizing out-of-fold (OOF) F1 before applying directly to held-out recordings.
Streaming alarm curves sweep decision thresholds against false alarms per minute of correct operation under zero-step grace ($g_0$) and one-step grace ($g_1$) matching windows.

\section{Extended Quantitative Ablations and Sensitivity Analysis}
\label{app:ablations}

To complement Section~\ref{sec:experiments} without duplicating its tables, Tables~\ref{tab:supp_progression_lambda} and~\ref{tab:supp_budget_stats} report full numeric breakdowns for three LIBERO-Mem diagnostic studies alongside paired bootstrap significance tests across both domains.

\begin{table}[t]
  \centering
  \caption{\textbf{Data-source progression and event-weight $\lambda$ sensitivity on LIBERO-Mem.}
  All rows average three independent training runs (Val: 300 total episodes per cell under the matched evaluation protocol matching Fig.~\ref{fig:robot_vla} and Fig.~\ref{fig:mechanism_deep}; Official Unseen: 600 total episodes per cell), reporting strict success (\%), repeated-task T3--T6 success (\%), and total post-completion overshoot counts (lower is better).
  (a) Progressive addition of Event Supervision (ES), Termination Alignment, closed-loop rollout ES, and Horizon Slicing monotonically cuts overshoots by 73\%--88\% across both \memory and PREM-style memory.
  (b) Varying the Event Supervision weight $\lambda$ across a $20\times$ range ($\lambda \in [0.1, 2.0]$) on \memory yields a wide, flat plateau (+14.0 to +20.0 pp over $\lambda = 0$) while cutting overshoots from 42 to 13.}
  \label{tab:supp_progression_lambda}
  \resizebox{\textwidth}{!}{%
  \begin{tabular}{@{}llcccccc@{}}
    \toprule
    \multicolumn{8}{l}{\textbf{(a) Data-Source Progression Across Demonstration, Termination Alignment, Rollout Event Supervision, and Horizon Slicing}} \\
    \midrule
    Backbone & Training Stage & Val All (\%) & Val T3--T6 (\%) & Val Overshoots & Unseen All (\%) & Unseen T3--T6 (\%) & Unseen Overshoots \\
    \midrule
    \multirow{6}{*}{\memory (Ours)} & Demos Only & 33.7 & 20.8 & 67 & 28.0 & 12.5 & 148 \\
     & + Demo Event Sup.\ (no rollouts) & 42.7 & 32.5 & 51 & 44.3 & 33.8 & 100 \\
     & Term.\ Align.\ (no Event Sup.) & 35.3 & 15.8 & 42 & 36.8 & 20.0 & 54 \\
     & Term.\ Align.\ + Demo Event Sup. & 51.3 & 42.5 & 25 & 51.2 & 45.0 & 34 \\
     & Term.\ Align.\ + Rollout Event Sup. & 52.7 & 51.7 & 18 & \textbf{51.3} & 46.7 & 30 \\
     & \cellcolor{crestblue}\textbf{Full \method (+ Horizon Slicing)} & \cellcolor{crestblue}\textbf{58.7} \upgain{+25.0} & \cellcolor{crestblue}\textbf{57.5} & \cellcolor{crestblue}\textbf{8} \downgain{88\%} & \cellcolor{crestblue}49.7 \upgain{+21.7} & \cellcolor{crestblue}\textbf{47.5} & \cellcolor{crestblue}\textbf{20} \downgain{86\%} \\
    \midrule
    \multirow{6}{*}{PREM-style} & Demos Only & 25.3 & 13.3 & 63 & 23.2 & 7.9 & 155 \\
     & + Demo Event Sup.\ (no rollouts) & 26.0 & 5.8 & 101 & 29.3 & 10.8 & 176 \\
     & Term.\ Align.\ (no Event Sup.) & 25.0 & 8.3 & 53 & 29.2 & 10.8 & 87 \\
     & Term.\ Align.\ + Demo Event Sup. & 37.3 & 20.8 & 44 & 42.5 & 28.8 & 64 \\
     & Term.\ Align.\ + Rollout Event Sup. & 46.3 & 33.3 & 39 & 44.8 & 31.7 & 63 \\
     & \cellcolor{crestblue}\textbf{Full \method (+ Horizon Slicing)} & \cellcolor{crestblue}\textbf{50.0} \upgain{+24.7} & \cellcolor{crestblue}\textbf{40.0} & \cellcolor{crestblue}\textbf{17} \downgain{73\%} & \cellcolor{crestblue}\textbf{46.8} \upgain{+23.7} & \cellcolor{crestblue}\textbf{39.6} & \cellcolor{crestblue}\textbf{23} \downgain{85\%} \\
    \midrule
    \multicolumn{8}{l}{\textbf{(b) Event-Weight $\lambda$ Sensitivity Sweep on \memory (Term.\ Align.\ + Rollout ES, 3 Runs / 300 Val Episodes)}} \\
    \midrule
    \multicolumn{2}{@{}l}{Event Supervision Weight $\lambda$} & Val All (\%) & Per-Run Val (\%) & Val T3--T6 (\%) & Val Overshoots & Overshoot Drop & Gain vs.\ $\lambda{=}0$ \\
    \midrule
    \multicolumn{2}{@{}l}{$\lambda = 0.0$ (Term.\ Align.\ only, no Event Sup.)} & 35.3 & 32.0 / 34.0 / 40.0 & 15.8 & 42 & -- & -- \\
    \multicolumn{2}{@{}l}{$\lambda = 0.1$} & 49.3 & 52.0 / 42.0 / 54.0 & 40.0 & 29 & \downgain{31\%} & \upgain{+14.0 pp} \\
    \rowcolor{rowgray}
    \multicolumn{2}{@{}l}{$\lambda = 0.5$ (Default used across paper)} & 52.7 & 48.0 / 46.0 / 64.0 & 51.7 & 18 & \downgain{57\%} & \upgain{+17.3 pp} \\
    \rowcolor{crestblue}
    \multicolumn{2}{@{}l}{\textbf{$\lambda = 1.0$ (Peak validation accuracy)}} & \textbf{55.3} & \textbf{58.0 / 51.0 / 57.0} & \textbf{53.3} & \textbf{13} & \downgain{69\%} & \upgain{+20.0 pp} \\
    \multicolumn{2}{@{}l}{$\lambda = 2.0$} & 52.0 & 57.0 / 50.0 / 49.0 & 45.0 & 18 & \downgain{57\%} & \upgain{+16.7 pp} \\
    \bottomrule
  \end{tabular}}
\end{table}

\begin{table}[t]
  \centering
  \caption{\textbf{Rollout interaction budget efficiency and paired bootstrap significance summary.}
  (a) Validation strict success (\%), repeated-task T3--T6 success (\%), and total overshoots on \memory across 0\%--100\% Stage~1 rollout budgets (3 runs / 300 Val episodes): 25\% of the budget (219 states) captures 92.0\% of all-task gain and 97.7\% of repeated-task gain while cutting overshoots by 75\%.
  (b) One-sided paired bootstrap $p$-values (resampling initial-state/run clusters for robotics and recordings for video with 2,000--20,000 replicates, step-down adjusted across multi-comparison families) for primary comparisons in Section~\ref{sec:experiments}.}
  \label{tab:supp_budget_stats}
  \resizebox{\textwidth}{!}{%
  \begin{tabular}{@{}lccccccc@{}}
    \toprule
    \multicolumn{8}{l}{\textbf{(a) Rollout Interaction Budget Efficiency on \memory (LIBERO-Mem Validation, 3 Runs / 300 Total Episodes)}} \\
    \midrule
    Interaction Budget & Rollout States & Val All (\%) & Per-Run Val (\%) & Gain vs.\ 0\% & Val T3--T6 (\%) & Val Overshoots & Share of Full Gain (All / T3--T6) \\
    \midrule
    0\% (Demos Only) & 0 / 861 & 33.7 $\pm$ 2.1 & 31.0 / 34.0 / 36.0 & -- & 20.8 & 67 & -- \\
    \rowcolor{crestblue}
    \textbf{25\% Budget} & \textbf{219 / 861} & \textbf{56.7 $\pm$ 4.5} & 54.0 / 53.0 / 63.0 & \upgain{+23.0 pp} & \textbf{56.7} & \textbf{17} \downgain{75\%} & \textbf{92.0\% / 97.7\%} \\
    50\% Budget & 432 / 861 & 56.0 $\pm$ 3.7 & 52.0 / 55.0 / 61.0 & \upgain{+22.3 pp} & 51.7 & 15 \downgain{78\%} & 89.3\% / 84.1\% \\
    \rowcolor{rowgray}
    \textbf{100\% Budget (Full \method)} & \textbf{861 / 861} & \textbf{58.7 $\pm$ 1.2} & 59.0 / 57.0 / 60.0 & \upgain{+25.0 pp} & \textbf{57.5} & \textbf{8} \downgain{88\%} & \textbf{100.0\% / 100.0\%} \\
    \midrule
    \multicolumn{8}{l}{\textbf{(b) Paired Bootstrap Significance Tests for Primary Dual-Domain Comparisons (Section~\ref{sec:experiments})}} \\
    \midrule
    \multicolumn{4}{@{}l}{Primary Comparison} & \multicolumn{2}{c}{Domain / Evaluation Split} & Observed Delta & Bootstrap $p$-value \\
    \midrule
    \multicolumn{4}{@{}l}{Four robot backbones (\memory, PREM-style, GRU, Attn) vs.\ Demos Only} & \multicolumn{2}{c}{LIBERO-Mem Sealed Unseen3} & $+15.4$ to $+22.6$ pp & $< 0.0001$ (all 4) \\
    \rowcolor{rowgray}
    \multicolumn{4}{@{}l}{\memory \method vs.\ Step-Reward RL (1$\times$) / Masked RWR} & \multicolumn{2}{c}{LIBERO-Mem Val (matched budget)} & $+24.0$ / $+26.0$ pp & $\le 0.0001$ \\
    \multicolumn{4}{@{}l}{$\pi_{0.5}$ VLA Termination Alignment vs.\ Demo Continuation (R1 / R2 / R3)} & \multicolumn{2}{c}{LIBERO-Mem Official Unseen} & $+10.0$ / $+21.8$ / $+16.7$ pp & $0.0009$ / $<0.0001$ / $0.0003$ \\
    \rowcolor{rowgray}
    \multicolumn{4}{@{}l}{Same-frame 2$\times$2 Event Supervision (\memory / PREM-style)} & \multicolumn{2}{c}{LIBERO-Mem Controlled (600 eps/cell)} & $+27.7$ / $+20.0$ pp & $< 0.0001$ \\
    \multicolumn{4}{@{}l}{Horizon Slicing shorter-goal stopping (\memory / PREM-style)} & \multicolumn{2}{c}{LIBERO-Mem Shorter-Goal (100 eps/arm)} & $+37.0$ / $+30.0$ pp & $0.0008$ / $0.0017$ \\
    \rowcolor{rowgray}
    \multicolumn{4}{@{}l}{Variable-pace Event Count vs.\ Time-Progress target (\memory, heavy pause)} & \multicolumn{2}{c}{LIBERO-Mem Variable-Pace (600 eps/arm)} & $+8.8$ pp & $0.0321$ \\
    \multicolumn{4}{@{}l}{Kaplan-Meier hold survival $S(60)$: \memory $\times$ Alignment interaction} & \multicolumn{2}{c}{LIBERO-Mem Unseen / Val} & $+0.24$ / $+0.35$ & $0.022$ / $0.014$ \\
    \rowcolor{rowgray}
    \multicolumn{4}{@{}l}{CaptainCook4D late-horizon AUROC (Steps 10+ / Steps 15+ vs.\ BASE)} & \multicolumn{2}{c}{CC4D Split $\mathcal{R}$ Test (109 recs)} & $+6.43$ / $+12.70$ pp & $0.0146$ / $0.0178$ \\
    \multicolumn{4}{@{}l}{CaptainCook4D Order Error AUROC (vs.\ No History / Shuffled / Time)} & \multicolumn{2}{c}{CC4D Split $\mathcal{R}$ Test (367 steps)} & $+6.54$ / $+2.79$ / $+3.37$ pp & $0.0002$ / $0.027$ / $0.027$ \\
    \rowcolor{rowgray}
    \multicolumn{4}{@{}l}{CaptainCook4D Next-Step Anticipation Top-1 Accuracy (vs.\ BC)} & \multicolumn{2}{c}{CC4D Anticipation Benchmark} & $+3.37$ pp & $0.0050$ \\
    \bottomrule
  \end{tabular}}
\end{table}

\paragraph{Data-source progression.}
Table~\ref{tab:supp_progression_lambda}a decomposes every training stage from pure demonstrations (\emph{Demos Only}) to full \method across validation (300 total episodes per cell, matched evaluation protocol consistent with Fig.~\ref{fig:robot_vla} and Fig.~\ref{fig:mechanism_deep}) and official unseen layouts (600 total episodes per cell) on \memory and PREM-style memory.
Two architecture-specific patterns emerge cleanly.
First, on multi-hypothesis \memory, attaching Event Supervision solely to static demonstrations (\emph{+Demo Event Sup.}, zero rollout interaction) already raises validation success from 33.7\% to 42.7\% (+9.0 pp) and official unseen success from 28.0\% to 44.3\% (+16.3 pp), showing that archived segment hypotheses organize progress counts even offline.
Second, combining Termination Alignment with Event Supervision drives steep, monotonic overshoot reductions on both backbones: on \memory, validation overshoots drop 88\% from 67 to 8 (unseen: 148 to 20, -86\%) as validation success reaches 58.7\% (+25.0 pp) and repeated-task T3--T6 climbs from 20.8\% to 57.5\%.
On single-state PREM-style memory, demo-only Event Supervision alone remains near baseline (26.0\% val), whereas adding closed-loop rollout Event Supervision lifts validation success by +9.0 pp over aligned demo supervision (37.3\% to 46.3\%), and Horizon Slicing raises full \method to 50.0\% val and 46.8\% unseen while cutting overshoots 73\% on val (63 to 17) and 85\% on unseen (155 to 23).

\paragraph{Sensitivity to event weight $\lambda$.}
Table~\ref{tab:supp_progression_lambda}b sweeps the Event Supervision weight $\lambda \in \{0.0, 0.1, 0.5, 1.0, 2.0\}$ on \memory over identical aligned rollout sets.
Every positive weight improves validation accuracy by +14.0 to +20.0 pp over $\lambda = 0.0$ (35.3\%), lifting repeated-task T3--T6 from 15.8\% to 40.0\%--53.3\% and cutting overshoots from 42 down to 13 at $\lambda = 1.0$ (-69\%).
The paper default $\lambda = 0.5$ sits comfortably inside this flat $20\times$ plateau (52.7\% all-task, 51.7\% T3--T6, 18 overshoots), showing that decoupled gradient clipping prevents auxiliary updates from destabilizing action cloning.

\paragraph{Rollout budget efficiency.}
Table~\ref{tab:supp_budget_stats}a tracks validation accuracy across 0\% to 100\% Stage~1 interaction budgets on \memory.
Rolling out only 25\% of training initial states (219 of 861) lifts all-task success from 33.7\% to 56.7\% (+23.0 pp, capturing 92.0\% of full-budget gain) and lifts repeated-task T3--T6 from 20.8\% to 56.7\% (+35.8 pp, capturing \textbf{97.7\%} of full-budget gain), while immediately cutting overshoots by 75\% (67 to 17).
Scaling from 25\% to 100\% primarily reduces run-to-run dispersion (SD falling from 4.5\% to 1.2\%) and halves remaining overshoots once more (17 to 8).
Because Stage~1 directly converts failed overshoots into completion-aligned stop demonstrations instead of relying on sparse scalar rewards, a modest rollout budget already resolves the dominant failure mode.

\paragraph{Statistical significance summary.}
Table~\ref{tab:supp_budget_stats}b compiles one-sided paired bootstrap significance tests for every primary comparison in Section~\ref{sec:experiments}.
For robotic manipulation and $\pi_{0.5}$ VLA evaluations, we resample matched initial-state and run clusters (2,000--20,000 replicates) so paired baseline and \method policies share identical starting scenes; for CaptainCook4D, we resample held-out test recordings as intact clusters and apply step-down adjustment across multi-comparison families.
Every primary comparison across multi-architecture generalization, matched-budget RL and RWR baselines, three rounds of $\pi_{0.5}$ VLA adaptation, same-frame Event Supervision, Horizon Slicing, variable-pace pauses, Kaplan-Meier hold survival interaction, and CaptainCook4D late-horizon, order-error, and anticipation benchmarks reaches significance ($p \le 0.032$, with core robotic and VLA comparisons at $p < 0.001$).

\section{Extended Egocentric Examples, Recipe Breakdown, and Trace Walkthroughs}
\label{app:visuals}

\begin{figure}[t]
  \centering
  \includegraphics[width=\textwidth]{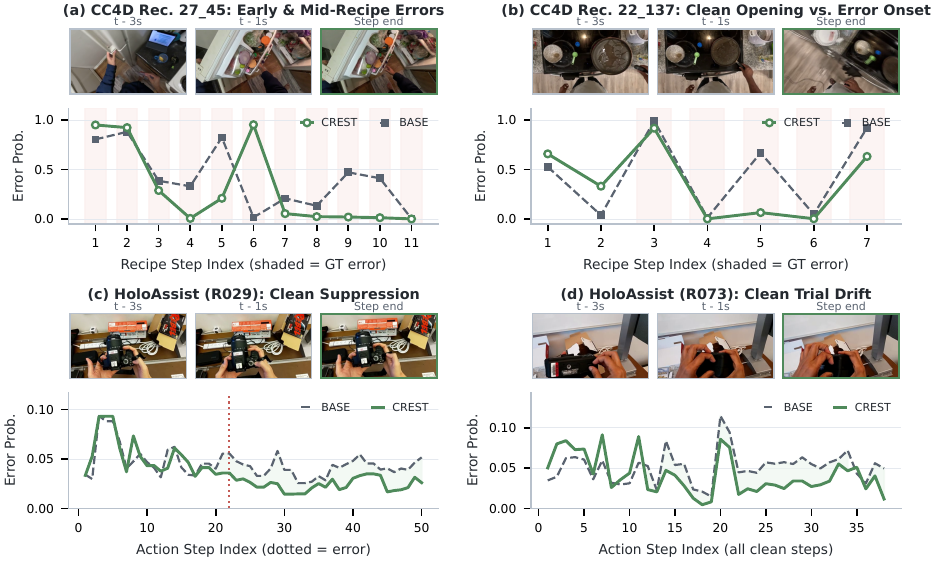}
  \caption{\textbf{Extended real-frame egocentric trajectories show sharper mistake localization on CaptainCook4D and lower false-alarm drift on HoloAssist.}
  Each panel pairs three causal frames ($t{-}3\text{s}$, $t{-}1\text{s}$, step end) with online error probabilities for \method (solid green) and BASE (dashed grey).
  (a)--(b) On CaptainCook4D recordings \texttt{27\_45} and \texttt{22\_137} (pink shading marks ground-truth errors), \method catches key early and mid-recipe mistakes, including the step~6 spike in \texttt{27\_45} missed by BASE.
  (c)--(d) On HoloAssist DSLR recordings \texttt{R029} (single dotted error at step~22) and \texttt{R073} (all clean steps), \method stays systematically below BASE across clean steps (green shaded margin), suppressing false-alarm drift.}
  \label{fig:supp_ego}
\end{figure}

Figure~\ref{fig:supp_ego} extends the qualitative storyboard in Fig.~\ref{fig:qualitative} with four additional real-frame egocentric trajectories spanning cooking (CaptainCook4D) and physical hardware assembly (HoloAssist).
On CaptainCook4D recording \texttt{27\_45} (Fig.~\ref{fig:supp_ego}a), \method assigns high probability to early measurement and preparation mistakes (steps~1--2) and produces a sharp 0.95 spike on the mid-recipe order-and-preparation error at step~6, where BASE stays near 0.02.
On recording \texttt{22\_137} (Fig.~\ref{fig:supp_ego}b), \method remains well-calibrated during clean initial preparation and tracks the onset of preparation and order mistakes cleanly.

\begin{figure}[t]
  \centering
  \includegraphics[width=0.90\textwidth]{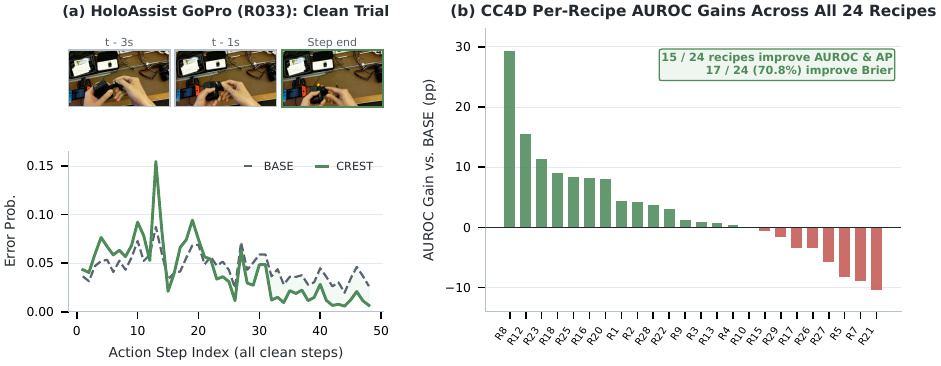}
  \caption{\textbf{Late-horizon false-alarm suppression on HoloAssist and broad per-recipe gains across all 24 CaptainCook4D test recipes.}
  (a) On HoloAssist \texttt{R033-12July-GoPro} (48 all-clean assembly steps), \method (solid green) stays systematically below BASE (dashed grey) throughout the second half of the procedure, curbing late false-alarm drift.
  (b) Sorted per-recipe AUROC gains over BASE across all 24 CaptainCook4D test recipes show broad generalization: \method improves 15/24 recipes in both AUROC and AP (green bars, up to $+29.3$ pp on R8) and 17/24 (70.8\%) in Brier calibration.}
  \label{fig:supp_waterfall}
\end{figure}

On HoloAssist (Fig.~\ref{fig:supp_ego}c--d and Fig.~\ref{fig:supp_waterfall}a), where mistakes are sparse across long sequences (median 63 steps per recording), false-alarm control governs practical usability.
Across four representative validation recordings (\texttt{R0027}, \texttt{R029}, \texttt{R033}, and \texttt{R073}), spanning 264 clean steps out of 271 total, \method lowers mean clean-step error probability by 22.9\% (0.0559 to 0.0431) and cuts clean-step false-alarm spikes (${\ge}0.10$) by 54.5\%, from 22 down to 10.
On the 48-step all-clean GoPro trial \texttt{R033-12July-GoPro} (Fig.~\ref{fig:supp_waterfall}a), \method remains consistently below BASE across the entire second half of the assembly task.

Figure~\ref{fig:supp_waterfall}b plots sorted per-recipe AUROC gains over BASE across all 24 CaptainCook4D test recipes.
\method improves 15/24 recipes in both Step AP and AUROC (up to $+29.3$ pp on R8 and $+15.5$ pp on R12) and 17/24 (70.8\%) in Brier calibration, with reliable gains on the longest 17--24 step recipes (R23 $+11.3$ pp, R16 $+8.3$ pp, R25 $+8.3$ pp, R20 $+8.1$ pp) where cumulative progress memory counters late-horizon drift.

\paragraph{Trace schema and open-source verification protocol.}
All logged evaluation traces preserve exact timestamps without interpolation or synthetic padding (Table~\ref{tab:supp_bundle}).
Robotic action logs record 20~Hz end-effector translation (\texttt{action\_0}--\texttt{2}), rotation (\texttt{action\_3}--\texttt{5}), gripper command (\texttt{action\_6}, $-1$ open to $+1$ closed), 9-d proprioception, and cumulative verified completion counts; paired 5~Hz \memory memory logs expose the four hypothesis segment counts ($n_{\mathrm{hyp}k}$), segment ages ($\tau_{\mathrm{hyp}k}$), and posterior log-weights ($\log w_{\mathrm{hyp}k}$), from which expected active segments $\mathbb{E}[n_{\mathrm{hyp}}] = \sum_k w_k n_{\mathrm{hyp}k}$ and Shannon entropy $H(w) = -\sum_k w_k \ln w_k$ reproduce Fig.~\ref{fig:memory_traces} directly.
Multi-horizon gripper waveforms log 20~Hz physical finger width (meters), gripper commands, and verified subgoal completion steps across 1$\times$ to 7$\times$ horizons (Fig.~\ref{fig:gripper_waveforms}).
Egocentric score CSVs report causal step-end mistake probabilities alongside ground-truth error indicators and multi-label mistake tags across all evaluated arms.

\begin{table}[t]
  \centering
  \caption{\textbf{Released visual assets and evaluation trace schema.}
  Each asset group links directly to its corresponding qualitative or mechanism figure in the paper for lightweight CPU verification without GPU hardware.}
  \label{tab:supp_bundle}
  \resizebox{\textwidth}{!}{%
  \begin{tabular}{@{}llll@{}}
    \toprule
    Asset Directory / File & Volume / Format & Contents \& Key Fields & Paper Reference \\
    \midrule
    \texttt{examples/robot\_vla\_keyframes/} & 6 RGB PNGs & Matched $\pi_{0.5}$ T1 rollouts at $t_K{-}20$, $t_K$, $t_K{+}40$ (Demo Cont.\ vs.\ \method) & Fig.~\ref{fig:qualitative}a \\
    \texttt{examples/egocentric\_real\_frames/} & 2 sheet PNGs & 3-frame causal RGB strips for CC4D (4 recs) and HoloAssist (4 recs) & Fig.~\ref{fig:qualitative}c--d, Figs.~\ref{fig:supp_ego}--\ref{fig:supp_waterfall} \\
    \texttt{examples/figures/} & 4 PNG figures & High-resolution copies of memory, gripper, egocentric, and recipe plots & Figs.~\ref{fig:memory_traces}, \ref{fig:gripper_waveforms}, \ref{fig:supp_ego}--\ref{fig:supp_waterfall} \\
    \addlinespace[2pt]
    \texttt{traces/robot\_closedloop/} & 12 CSV files & T3/T6 20~Hz action + 5~Hz \memory memory logs; T1/T3/T5/T6 gripper waveforms & Figs.~\ref{fig:memory_traces}, \ref{fig:qualitative}b, \ref{fig:gripper_waveforms} \\
    \texttt{traces/egocentric\_scores/} & 2 CSV files & Step-end error probabilities for CC4D (6 recs, 60 steps) \& HoloAssist (4 recs, 271 steps) & Fig.~\ref{fig:qualitative}c--d, Figs.~\ref{fig:supp_ego}--\ref{fig:supp_waterfall} \\
    \texttt{traces/trace\_summary.json} & 1 JSON manifest & Machine-readable episode outcomes, completion steps, and aggregate trace statistics & All evaluation traces \\
    \bottomrule
  \end{tabular}}
\end{table}

\paragraph{Walkthrough of released robotic and egocentric traces.}
\begin{itemize}
  \item \textbf{Pretrained $\pi_{0.5}$ VLA keyframes:} Directory \path{examples/robot_vla_keyframes/} contains six RGB frames from identical LIBERO-Mem T1 starting states at $t_K{-}20$, $t_K$, and $t_K{+}40$ control steps (Fig.~\ref{fig:qualitative}a). Demo continuation completes bowl placement at step~126 before descending to re-grasp the completed bowl at step~166, whereas Termination Alignment finishes at step~121 and maintains a steady open-gripper \texttt{STOP} hold through step~161.
  \item \textbf{Closed-loop robot action and \memory traces:} Directory \path{traces/robot_closedloop/} ships paired BASE and \method action and memory logs for rescued episodes on 3-repeat T3 and 7-repeat T6 (Figs.~\ref{fig:memory_traces} and~\ref{fig:qualitative}b), plus four multi-horizon gripper-width traces (\texttt{T1}, \texttt{T3}, \texttt{T5}, \texttt{T6}; Fig.~\ref{fig:gripper_waveforms}). On T3, BASE finishes 3/3 at step~238 before overshooting at step~278 (final $\mathbb{E}[n_{\mathrm{hyp}}]{=}1.09$), whereas \method completes at step~227 and holds cleanly to step~320 (reaching the 16-segment cap). On T6, BASE stalls at 2/7 subgoals ($\mathbb{E}[n_{\mathrm{hyp}}]{=}1.82$, final entropy 0.99~nats), whereas \method finishes all 7/7 cycles by step~496, holds through step~655, sustains the 16-segment cap ($8.8\times$ higher), and preserves posterior diversity (final entropy 1.36~nats). Across all four gripper waveforms, BASE collapses to 0.40--1.10~cm on post-completion re-grasps, whereas \method locks flat at 7.98--8.00~cm open-gripper hold.
  \item \textbf{Egocentric score traces and frame sheets:} Directory \path{traces/egocentric_scores/} ships step-level predictions for 6 CaptainCook4D test recordings (60 annotated steps across 6 causal arms: \texttt{28\_50}, \texttt{27\_45}, \texttt{22\_137}, \texttt{8\_45}, \texttt{17\_43}, and \texttt{7\_50}) and 4 HoloAssist validation recordings (271 steps across \method, BASE, and \texttt{SlotState\_Shuf}), paired with 3-frame contact sheets in \path{examples/egocentric_real_frames/} and the machine-readable \path{traces/trace_summary.json} manifest.
\end{itemize}

\paragraph{Reproducibility and deployment verification.}
Every qualitative trajectory and summary statistic can be verified directly with standard Python on CPU.
Applying a row-wise softmax over \texttt{logw\_hyp0}--\texttt{logw\_hyp3} in \path{traces/robot_closedloop/T6_rescued_*_memory.csv} reproduces the expected latent segment counts ($\mathbb{E}[n_{\mathrm{hyp}}]$ reaching 16.00 vs.\ 1.82) and Shannon entropies (1.36 vs.\ 0.99~nats at episode end) plotted in Fig.~\ref{fig:memory_traces}.
Filtering \texttt{is\_error} $= 0$ in \path{traces/egocentric_scores/holoassist_selected_step_scores.csv} directly verifies the 22.9\% clean-step probability reduction (0.0559 to 0.0431) and 54.5\% drop in clean-step spikes ${\ge}0.10$ (22 to 10 across 264 clean steps).
Finally, discarding the linear Event Probe $g_\psi$ (4.6K--13.3K parameters) prior to deployment yields identical inference parameter counts, FLOPs, and numerically identical task predictions relative to the matched baseline architecture (Table~\ref{tab:overhead}).

\end{document}